\documentclass[10pt,twocolumn,letterpaper]{article}
\usepackage[pagenumbers]{cvpr}

\usepackage{iftex}
\ifLuaTeX
  \usepackage[OT1]{fontenc}
  \usepackage{luacolor,lua-ul}
  \LuaULSetHighLightColor{yellow}
  
\else
  
\fi

\definecolor{scenarioink}{HTML}{773944}
\definecolor{scenariowash}{HTML}{FDF0F3}

\newcommand{\VPPilotGap}{0.060}
\newcommand{\VPPilotCaseGain}{7.997}

\newcommand{\VPRecordedPos}{11.934}
\newcommand{\VPRecordedNeg}{-10.498}

\newcommand{\VPMatSide}{1.560}

\newcommand{\VPMatLoo}{1.128}
\newcommand{\VPMatHeadroom}{0.715}
\newcommand{\VPSliceMax}{0.156}

\newcommand{\VPMatWins}{26}

\newcommand{\VPMatHeadTwoShare}{98}

\newcommand{\VPMatOneBad}{5}

\newcommand{\VPPilotNearTie}{14}

\newcommand{\VPMatrixRows}{%
\VPgroup{7}{Target actor M003}
M003/001\VPflip & $-$19.345 & $-$18.195 & $-$18.165 & 3 & \textbf{{\boldmath$-$}0.118} & \textbf{+2.233}\\
M003/002\VPflip & $-$6.206 & $-$8.672 & $-$5.714 & 2 & \textbf{{\boldmath$-$}11.658} & \textbf{+1.301}\\
M003/003\VPflip & 5.803 & 6.317 & 8.941 & 3 & \textbf{{\boldmath$-$}10.498} & \textbf{+11.934}\\
M003/004\VPflip & 12.287 & 12.287 & 12.308 & 3 & \textbf{{\boldmath$-$}0.081} & \textbf{+0.042}\\
\VPgroup{7}{Target actor W009}
W009/001\VPflip & 10.703 & 13.013 & 13.101 & 3 & \textbf{{\boldmath$-$}0.353} & \textbf{+5.375}\\
W009/002 & $-$10.698 & \textbf{6.173} & 6.173 & 4 & +11.397 & +23.122\\
W009/003 & $-$13.300 & \textbf{1.109} & 1.109 & 4 & +0.520 & +36.725\\
W009/004 & $-$1.831 & \textbf{0.447} & 0.447 & 4 & +0.118 & +5.504\\
\midrule
All 32 pairs & $-$2.824 & 1.560 & 2.275 & 26 & $-$11.658 & +36.725\\}

\newcommand{\VPXClips}{1{,}248}

\newcommand{\VPXSideFrac}{0.584}

\newcommand{\VPXSide}{2.352}

\newcommand{\VPXHeadroom}{0.880}
\newcommand{\VPXVox}{3.180}

\newcommand{\VPXRegret}{0.051}

\newcommand{\VPXErr}{6.7}
\newcommand{\VPXRecover}{94.2}
\newcommand{\VPXRecoverPred}{83.8}
\newcommand{\VPXWrongN}{84}
\newcommand{\VPXWrongMean}{0.76}
\newcommand{\VPXMarginMean}{2.05}

\newcommand{\VPXBestOther}{0.708}
\newcommand{\VPXBestOtherRec}{80.5}
\newcommand{\VPXRuleGain}{0.709}
\newcommand{\VPXAccSide}{93.3}
\newcommand{\VPXAccFront}{93.3}

\newcommand{\VPXHarmful}{35}

\newcommand{\VPXFullHarm}{2.8}
\newcommand{\VPXAudioHarm}{79}

\newcommand{\VPXShuffleDrop}{0.248}
\newcommand{\VPXAudioDrop}{0.104}
\newcommand{\VPXBinaryDrop}{0.022}
\newcommand{\VPXJointDrop}{0.084}
\newcommand{\VPXMotionDrop}{0.088}

\newcommand{\VPXThrHarm}{2.3}
\newcommand{\VPXThrDrop}{0.018}
\newcommand{\VPXThrCancel}{37}
\newcommand{\VPXThrCancelHarm}{6}
\newcommand{\VPXVisualSi}{3.034}

\newcommand{\VPXActTrain}{8}
\newcommand{\VPXActVal}{2}
\newcommand{\VPXActTest}{2}
\newcommand{\VPXActAll}{12}
\newcommand{\VPXPerActor}{624}

\newcommand{\VPXWideGain}{0.79}

\newcommand{\VPXShortHarm}{4.6}

\newcommand{\VPXLongHarm}{2.3}
\newcommand{\VPXMinTRegret}{0.168}

\newcommand{\VPXCIAudioLo}{0.092}
\newcommand{\VPXCIAudioHi}{0.152}
\newcommand{\VPXDiffAudio}{0.121}
\newcommand{\VPXCIFixedLo}{0.752}
\newcommand{\VPXCIFixedHi}{0.906}
\newcommand{\VPXFoldGain}{0.812}
\newcommand{\VPXFoldGainSd}{0.059}
\newcommand{\VPXFoldAcc}{93.8}
\newcommand{\VPXFoldAccSd}{0.5}

\newcommand{\VPXFoldMinGain}{0.736}

\newcommand{\VPXSirRuleGain}{0.159}

\newcommand{\VPXSirMinDiff}{0.362}
\newcommand{\VPXSirMaxDiff}{1.058}
\newcommand{\VPXLatFixed}{18.63}

\newcommand{\VPXLatAdd}{0.49}
\newcommand{\VPXLatFusion}{37.86}
\newcommand{\VPXMbpsOne}{3.86}
\newcommand{\VPXMbpsTwo}{7.72}
\newcommand{\VPXMlpSi}{3.171}
\newcommand{\VPXMlpParams}{401}

\newcommand{\VPXLamRangeLo}{3.120}

\newcommand{\VPXCohLD}{1.996}
\newcommand{\VPXCohFD}{2.116}

\newcommand{\VPXBinZero}{73.6}

\newcommand{\VPXMissed}{49}

\newcommand{\VPXWideRec}{79.8}

\newcommand{\VPXWideOverAudio}{0.14}
\newcommand{\VPXZeroOverAudio}{0.12}

\newcommand{\VPXSepOverAudio}{0.16}

\newcommand{\VPXSeaOverAudio}{0.13}

\newcommand{\VPXTempAudioSi}{3.12}
\newcommand{\VPXTempAudioHarm}{58}
\newcommand{\VPXTempAvSi}{3.20}
\newcommand{\VPXTempAvHarm}{33}

\newcommand{\VPXWerFixed}{27.84}
\newcommand{\VPXWerAudio}{26.31}
\newcommand{\VPXWerVox}{25.46}
\newcommand{\VPXIdFixed}{8.50}
\newcommand{\VPXIdAudio}{6.75}
\newcommand{\VPXIdVox}{5.25}
\newcommand{\VPXIdEvents}{400}

\newcommand{\VPXFoldAudioDiffLo}{0.100}
\newcommand{\VPXFoldAudioDiffHi}{0.141}

\newcommand{\VPXHarmCut}{55.7}

\newcommand{\VPXSirTrainLow}{+1.34}
\newcommand{\VPXSirTrainHigh}{-0.55}

\newcommand{\VPXMidTRegret}{0.104}

\newcommand{\VPXLongTRegret}{0.037}

\newcommand{\VPXMainRows}{%
\VPgroup{12}{One-view policies that decide at $t_0$ from the arrived prefix}
Always front & none & 2.066 & $-$0.286 & 1.166 & $-$32.5 & 41.6 & 0.0 & 100.0 & 0 & 0.0 & \textcolor{gray!70}{--}\\
Always side ($=g_{\rm tr}$) & none & 2.352 & 0.000 & 0.880 & 0.0 & 58.4 & 100.0 & 0.0 & 1,248 & 41.6 & 41.6\\
Plug-and-Steer-style~\cite{plug} & routing conf. & 3.034 & +0.682 & 0.197 & 77.6 & 83.0 & 82.6 & 83.6 & 687 & 6.8 & 12.4\\
TalkNet-style~\cite{asdTalkNet} & speaker conf. & 2.945 & +0.593 & 0.287 & 67.4 & 78.8 & 75.9 & 83.0 & 641 & 7.1 & 13.7\\
Sync-style~\cite{syncInWild} & AV sync & 2.982 & +0.630 & 0.250 & 71.6 & 80.0 & 80.4 & 79.6 & 692 & 8.5 & 15.3\\
Audio-only ridge & audio & \underline{3.059} & \underline{+0.708} & \underline{0.172} & \underline{80.5} & \underline{84.9} & \underline{84.9} & \underline{84.8} & 698 & \underline{6.3} & \underline{11.3}\\
Visual-only ridge & mouth & 3.034 & +0.682 & 0.198 & 77.5 & 83.7 & 83.1 & 84.6 & 686 & 6.4 & 11.7\\
\rowcolor{VPours}\textbf{VoxPivot (ours)} & audio + mouth & \textbf{3.180} & \textbf{+0.829} & \textbf{0.051} & \textbf{94.2} & \textbf{93.3} & \textbf{93.3} & \textbf{93.3} & 715 & \textbf{2.8} & \textbf{4.9}\\
$\Delta$ vs.\ audio-only ridge & & \VPdelta{+0.121} & \VPdelta{+0.121} & \VPdelta{$-$0.121} & \VPdelta{+13.7} & \VPdelta{+8.4} & \VPdelta{+8.4} & \VPdelta{+8.5} &  & \VPdelta{$-$3.5} & \VPdelta{$-$6.4}\\
\VPgroup{12}{One-view references that read the true SIR or test scores}
True-SIR rule & true SIR & 2.511 & +0.159 & 0.721 & 18.1 & 66.4 & 85.5 & 39.7 & 936 & 25.1 & 33.4\\
Per-clip rule & test scores & 3.061 & +0.709 & 0.170 & 80.6 & 85.2 & 87.0 & 82.7 & 724 & 7.2 & 12.4\\
Per-mixture oracle & test scores & 3.232 & +0.880 & 0.000 & 100.0 & 100.0 & 100.0 & 100.0 & 729 & 0.0 & 0.0\\}
\newcommand{\VPXAblRows}{%
\rowcolor{VPours}\textbf{VoxPivot (full)} & 23 & \textbf{3.180} & \textcolor{gray!70}{--}\\
\VPgroup{4}{Input or training target changed, refit}
w/o audio statistics & 8 & 3.076 & $-$0.104 [$-$0.134, $-$0.077]\\
w/o motion statistics & 21 & 3.092 & $-$0.088 [$-$0.115, $-$0.061]\\
w/o joint correlations & 18 & 3.096 & $-$0.084 [$-$0.109, $-$0.058]\\
shuffled mouth frames & 23 & 2.932 & $-$0.248 [$-$0.288, $-$0.208]\\
binary better-view label & 23 & 3.159 & $-$0.022 [$-$0.041, $-$0.001]\\
\VPgroup{4}{Decision threshold, same fit}
fixed $\tau=0.25$\,dB & 23 & \underline{3.162} & $-$0.018 [$-$0.027, $-$0.010]\\}
\newcommand{\VPXAblBRows}{%
\rowcolor{VPours}\textbf{VoxPivot (full)} & 715 & \underline{2.8} & \underline{4.9}\\
\VPgroup{4}{Input or training target changed, refit}
w/o audio statistics & 686 & 5.0 & 9.2\\
w/o motion statistics & 684 & 5.0 & 9.2\\
w/o joint correlations & 723 & 6.0 & 10.4\\
shuffled mouth frames & 658 & 8.4 & 16.0\\
binary better-view label & 705 & 3.1 & 5.5\\
\VPgroup{4}{Decision threshold, same fit}
fixed $\tau=0.25$\,dB & 678 & \textbf{2.3} & \textbf{4.3}\\}
\newcommand{\VPXRobustBodyRows}{%
\VPgroup{6}{Test actors}
\rowcolor{VPours}Held-out pair (main) & 2.352 & 3.180 & 3.232 & +0.829 & 94.2\\
Six-fold, VoxPivot & 2.387 & 3.199 & 3.247 & +0.812{\scriptsize$\pm$0.059} & 94.4\\
Six-fold, audio-only ridge & 2.387 & 3.081 & 3.247 & +0.694{\scriptsize$\pm$0.065} & 80.6\\
\VPgroup{6}{Side camera, frozen Falcon}
30\textdegree{}$\to$60\textdegree{}, new actors, calibrated & 2.55 & 3.34 & 3.54 & +0.79 & 79.8\\
\VPgroup{6}{Decision time}
\rowcolor{VPband}\multicolumn{6}{@{}l}{\textit{Scored on the corresponding suffix}}\\
$t_0={}$0.3\,s & 2.304 & 3.065 & 3.169 & +0.761 & 88.0\\
$t_0={}$1.0\,s & 2.412 & 3.173 & 3.221 & +0.761 & 94.0\\}

\definecolor{cvprblue}{rgb}{0.21,0.49,0.74}
\usepackage{colortbl,multirow}
\definecolor{VPband}{gray}{0.935}\definecolor{VPours}{rgb}{0.89,0.935,0.98}
\newcommand{\VPdelta}[1]{\textcolor{ForestGreen}{#1}}
\newcommand{\VPflipsym}{\ensuremath{\updownarrow}}\newcommand{\VPflip}{\,\VPflipsym}
\newsavebox{\VPtabbox}
\usepackage{trimclip}
\newcommand{\VPfit}[4]{\sbox{\VPtabbox}{\setlength{\tabcolsep}{0pt}\begin{tabular}{@{}#3@{}}\toprule#4\end{tabular}}%
\wlog{VPFIT natural \the\wd\VPtabbox\space target \the\dimexpr#1\relax}%
\ifdim\dimexpr\wd\VPtabbox+#2\dimexpr2pt\relax\relax>#1\relax
  {\setlength{\tabcolsep}{2pt}\sbox{\VPtabbox}{\begin{tabular}{@{}#3@{}}\toprule#4\end{tabular}}%
   \resizebox{#1}{!}{\clipbox{0pt 0pt 0pt 0pt}{\usebox{\VPtabbox}}}}%
\else
  \setlength{\tabcolsep}{\dimexpr(#1-\wd\VPtabbox)/#2\relax}%
  \clipbox{0pt 0pt 0pt 0pt}{\begin{tabular}{@{}#3@{}}\toprule#4\end{tabular}}%
\fi}
\newcommand{\VPgroup}[2]{\rowcolor{VPband}\multicolumn{#1}{@{}l}{\textbf{\textit{#2}}}\\}

\newcommand{\runin}[1]{\par\noindent\textbf{#1}\hspace{0.5em}\ignorespaces}
\usepackage{vpgrid}
\makeatletter\let\VPgrid@snap\relax\makeatother
\makeatletter\apptocmd{\@maketitle}{\vskip 5.72pt}{}{}\makeatother
\usepackage[pagebackref,breaklinks,colorlinks,allcolors=cvprblue]{hyperref}
\hypersetup{pdfauthor={Haoyang Wu, Ziqian Wang, Shoudong Han, Taoran Fu, Chaoyue Li, Heng Li, Wen Yang, Jiachen Luo, Zhenhao Zhang, Hao Geng, Zhenyang Xie},pdftitle={VoxPivot: Interference-Aware Camera Selection for Target Speech Extraction},pdfsubject={Choosing a camera view from the arrived prefix for audio-visual target speech extraction}}
\title{\raisebox{-0.13em}{\includegraphics[height=1.04em]{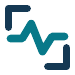}}\hspace{0.22em}VoxPivot: Interference-Aware Camera Selection for Target Speech Extraction}
\author{\normalsize Haoyang Wu\textsuperscript{1,*}\quad Ziqian Wang\textsuperscript{2,*}\quad Shoudong Han\textsuperscript{1}\quad Taoran Fu\textsuperscript{3}\quad Chaoyue Li\textsuperscript{1}\quad Heng Li\textsuperscript{1}\\
\normalsize Wen Yang\textsuperscript{1}\quad Jiachen Luo\textsuperscript{4}\quad Zhenhao Zhang\textsuperscript{5}\quad Hao Geng\textsuperscript{6}\quad Zhenyang Xie\textsuperscript{7}\\[3pt]
\small \textsuperscript{1}Huazhong University of Science and Technology\quad \textsuperscript{2}Beijing Institute of Technology\quad \textsuperscript{3}Xi'an Jiaotong-Liverpool University\\
\small \textsuperscript{4}Independent Researcher\quad \textsuperscript{5}Tsinghua University\quad \textsuperscript{6}Shanghai Maritime University\\
\small \textsuperscript{7}Jiangxi University of Water Resources and Electric Power\quad \textsuperscript{*}Equal contribution.}
\newcommand{\platepath}[1]{\IfFileExists{figures/tikz/#1.pdf}{\includegraphics[width=\textwidth]{figures/tikz/#1.pdf}}{\oldplatepath{#1}}}
\newcommand{\oldplatepath}[1]{\IfFileExists{figures/vox_pivot/#1.pdf}{\includegraphics[width=\textwidth]{figures/vox_pivot/#1.pdf}}{\IfFileExists{figures/print_fixes/#1.pdf}{\includegraphics[width=\textwidth]{figures/print_fixes/#1.pdf}}{\includegraphics[width=\textwidth]{figures/v5/#1.pdf}}}}
\newcommand{\platecol}[3]{\begin{figure}[!t]\centering\includegraphics[width=\columnwidth]{figures/tikz/#1.pdf}\caption{#3}\label{fig:#2}\end{figure}}
\newcommand{\plate}[3]{\begin{figure*}[!t]\centering\platepath{#1}\caption{#3}\label{fig:#2}\end{figure*}}

\begin{document}
\maketitle\VPgridon
\begin{abstract}
\begingroup\parfillskip=0pt
Audio-visual target speech extraction uses facial video to recover a designated speaker from a single-microphone mixture. Under a one-stream acquisition constraint, a system must select a camera using only the audio and current view observed so far. We show that changing the interferer can reverse which view yields better extraction, even when the target videos and extractor remain fixed. We propose \textbf{VoxPivot}, a causal camera-selection policy that predicts the difference in extraction quality between two views from audio-visual prefix statistics. Offline paired-view replay supplies supervision with the mixture and extractor fixed. Inference uses audio statistics, mouth motion, and their correlations, without the alternative view or future frames. Our analysis shows that outperforming the best fixed camera requires the prefix-conditional expected quality difference to take both positive and negative values; view reversals alone are insufficient. On 1,248 mixtures from held-out actors, VoxPivot improves scale-invariant signal-to-distortion ratio improvement (SI-SDRi) by 0.829 dB over the best fixed camera, recovering 94.2\% of the per-mixture oracle headroom. Compared with an audio-only ridge selector, it gains 0.121 dB and reduces harmful switches from 79 to 35. The advantage persists across six actor folds and three extraction backbones.\par\endgroup

\end{abstract}

\begin{figure}[t]\centering\includegraphics[width=\columnwidth]{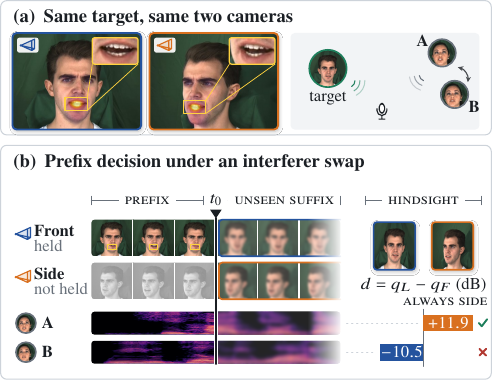}\caption{\textbf{The camera that helps extraction more depends on the interferer, and it must be chosen before its frames arrive.} (a) A front and a side camera film one target while one microphone records the target and an interferer, and heat maps show mouth motion over the prefix. (b) A prefix policy sees the mixture and the held front camera up to $t_0$ and must commit before the suffix arrives (blurred), and the greyed side prefix is not available to it. With target M003/003 and both views fixed, swapping interferer A (W009/001) for B (W009/003) moves the signed margin $d=q_L-q_F$ of frozen Falcon from $+\VPRecordedPos$\,dB to $\VPRecordedNeg$\,dB (bars), so a camera fixed to the side is right under A ($\checkmark$) and wrong under B ($\times$). The marks score this fixed camera, not VoxPivot.}\label{fig:task}\end{figure}

\section{Introduction}
Audio-visual (AV) target speech extraction takes a single-microphone mixture and facial video of a designated speaker and outputs that speaker's speech~\cite{listen,avConversation}. Without video, monaural separators disentangle voices from spectral and temporal structure~\cite{audConvTasNet,audTFGridNet}, and speaker-conditioned extractors identify the designated speaker from an enrollment recording~\cite{tseSpEx,tseVoiceFilter}. Adding a camera filming the scene lets facial appearance and lip motion designate the target speaker and guide extraction through acoustic interference~\cite{avSeeingNoise,avMuse,avVisualVoice}. When synchronized cameras film the same speaker from different angles, multi-view extractors fuse these streams~\cite{yang}, and streaming extractors condition on the given view~\cite{falcon}. A second camera offers a second angle on the mouth, and when a steerable camera or a limited uplink delivers one view at a time, the system must choose a view before its frames arrive.

Existing methods in this branch incorporate camera streams along two directions. The first direction fuses synchronized camera streams~\cite{yang} or lip motion~\cite{avSepFormer,avJointAttention,avTDFNet,avCTCNet} with audio representations. The second direction conditions extraction on visual features~\cite{falcon} or uses vision to route the output of an audio separator~\cite{plug}. Both directions process a given visual stream or a predefined set of views, and neither evaluates which camera to acquire before its frames arrive. However, as shown in Fig.~\ref{fig:task}, the better view can flip although the target videos are held fixed. We hold the designated speaker clip M003/003 of MEAD~\cite{mead}, its front camera $F$, its left-$30^\circ$ side camera $L$ and the frozen Falcon extractor~\cite{falcon} fixed and change only the interferer. The \emph{signed margin} $d$, the scale-invariant signal-to-distortion ratio improvement~\cite{sdr} (SI-SDRi) under the side camera minus that under the front camera, then moves from $+\VPRecordedPos$\,dB with interferer W009/001 to $\VPRecordedNeg$\,dB with interferer W009/003. Across the recorded matrix of Table~\ref{tab:matrix}, which pairs each of eight target clips with four interferers, the signed margin changes sign for five target clips and exceeds 1\,dB in both directions for two.

Turning these reversals into an online gain before acquisition raises three coupled challenges. First, a deployable selector must commit at the decision time $t_0$ from the arrived prefix of the mixture and one held camera, without seeing either suffix video or the unheld view, whereas the per-mixture oracle picks the better view of each mixture in hindsight from both suffix videos and the clean target speech. Second, because the target videos stay unchanged while the sign of the margin follows the interferer, picture quality cannot supervise selection, and on our pilot an image-quality rule picks the front view for every mixture and trails the side camera by 3.13\,dB. Third, realized flips do not guarantee that switching beats a fixed camera, because the side camera wins $\VPMatWins$ of the 32 matrix mixtures and two target clips supply nearly all of the oracle headroom, the mean gain of the per-mixture oracle over the best fixed camera, so wrong switches on majority cases or on near ties can erase the occasional large win.

We address these challenges with \textbf{VoxPivot}, which predicts from the arrived prefix which camera view yields better target speech on the suffix. First, a \emph{prefix policy} maps causal audio-visual statistics of the arrived prefix through an actor-balanced ridge regressor to a predicted signed margin, whose sign selects the next camera. Second, offline \emph{paired-view replay} holds the mixture, the target, the extractor and the scoring window fixed and swaps only the visual input, yielding one measured signed margin per mixture for training and scoring while never entering test-time inputs. Third, we decompose policy regret into wrong decisions weighted by margin magnitude and show that even the best prefix policy beats the best fixed camera only where the prefix-conditional mean of the signed margin changes sign. Splitting actors before forming mixtures keeps every test speaker out of training in either recording role.

On $\VPXClips$ test mixtures of $\VPXActTest$ unseen actors with frozen Falcon, VoxPivot reaches $\VPXVox$\,dB against $\VPXSide$\,dB for the best fixed camera and recovers $\VPXRecover\%$ of the $\VPXHeadroom$\,dB oracle headroom while acquiring one view at a time. Against an audio-only selector that reads the same prefix, it adds $\VPXDiffAudio$\,dB, cuts harmful switches from $\VPXAudioHarm$ to $\VPXHarmful$ and stays ahead in each of six actor folds. Across these folds it gains $\VPXFoldGain\pm\VPXFoldGainSd$\,dB over the best fixed camera, whereas a rule that reads the true signal-to-interference ratio (SIR) gains only $\VPXSirRuleGain$\,dB. With AV-SepFormer~\cite{avSepFormer} or SEANet~\cite{seanet} as the extractor, it still exceeds the audio-only selector by $\VPXSepOverAudio$ and $\VPXSeaOverAudio$\,dB, and in conversations of real speakers it lowers both the word error rate and the identity errors of the target.

\textbf{Our contributions are as follows:}
\begin{itemize}
\item We formulate \textbf{camera selection before acquisition} for AV target speech extraction under a one-stream constraint, and show on MEAD mixtures that changing only the interferer reverses the preferred camera.
\item We propose \textbf{VoxPivot}, a prefix policy that predicts the signed margin from causal audio-visual statistics and learns from margins measured by \textbf{paired-view replay}. Under a speaker-disjoint protocol it recovers most of the oracle headroom in every actor fold, outperforms an audio-only selector with three different extractors, and makes fewer than half as many harmful switches.
\item We analyze \textbf{when a prefix policy can beat a fixed camera} by relating regret to margin-weighted errors, and show that VoxPivot exceeds the equal-margin break-even prediction because its errors fall on near ties.
\end{itemize}

\plate{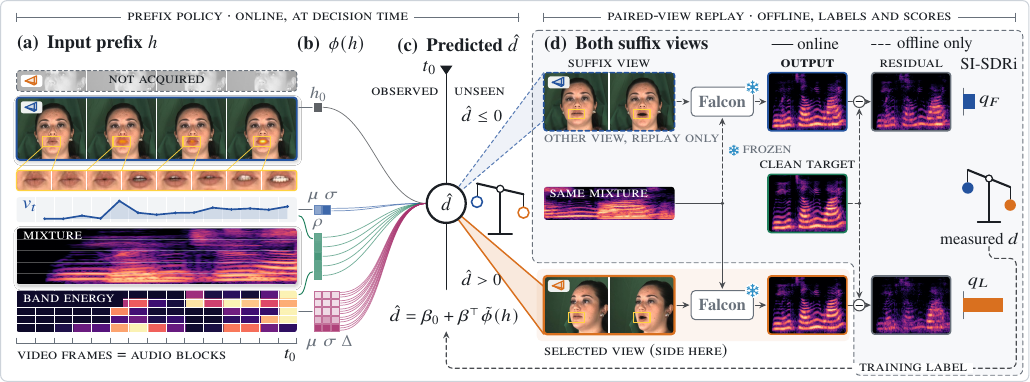}{architecture}{\textbf{VoxPivot decides online from the prefix, and paired-view replay labels and scores it offline.} A pilot mixture with target W009/003 and interferer M003/004 illustrates each step. Solid elements run online at test time, and dashed elements in the shaded zone run only offline for training labels and scoring. (a)--(c) The prefix policy pools the arrived prefix $h$, namely the held camera's mouth motion trace $v_t$ and the band log-energies of the mixture, with their correlations $\rho$ and the held-camera indicator $h_0$ into $\phi(h)\in\mathbb{R}^{23}$, and a ridge predictor maps $\phi(h)$ to the predicted signed margin $\hat d$ (hollow scale weights), whose sign selects the next camera. Online, only the selected view, the side view in this example, is acquired and extracted once. (d) Offline, paired-view replay runs frozen Falcon on both suffix views with the same mixture, and the measured margin $d=q_L-q_F$ (filled scale weights) supplies training labels and test scores but never inputs.}
\section{Related Work}
\runin{Audio-visual target speech extraction.} Extractors isolate a designated speaker from a monaural mixture by conditioning separation on speaker cues or synchronized facial video. Monaural networks separate overlapping voices from convolutional, recurrent, attention or spectral structure~\cite{audConvTasNet,audDPRNN,audSepFormer,audTFGridNet}, whereas speaker-conditioned extractors identify the designated speaker from an enrollment recording~\cite{tseSpEx,tseSpExPlus,tseVoiceFilter,tseVoiceFilterLite}. Audio-visual extractors, often trained on talking-face corpora~\cite{dataLRS3}, designate that speaker with a filmed face~\cite{listen,avConversation,avSeeingNoise} and draw on lip motion, static appearance, phonetic structure or asynchronous context~\cite{avMuse,avSelectiveLips,avVisualVoice,avFaceFilter,avVCSE,avReadingListen}. Recent designs decouple audio reconstruction from visual attribution~\cite{avDAVE}, fuse multiple enrollment cues~\cite{tseMultimodal}, or follow listener gaze to select the designated speaker~\cite{tseGaze}. Despite these advances, these extractors all take their visual cue from a camera chosen in advance. Unlike fixed-view extractors, VoxPivot decides from the arrived prefix which camera view to acquire next before any frames of the suffix video become available.

\runin{Multi-view fusion and visual routing.} These models combine visual features with acoustic representations or steer separated audio streams. Single-view fusion networks couple audio and video through cross-attention, top-down conditioning and reciprocal blocks~\cite{avSepFormer,avJointAttention,avTDFNet,avCTCNet,avIIANet}, and several extensions add visual speech recovery, competing talkers or co-occurring faces~\cite{avSpeechChain,avReverseAttention,avCoOccFace}. Most similar to our work are multi-view fusion~\cite{yang}, which learns cross-camera relationships in training and supports inference with fewer views, Falcon~\cite{falcon}, which conditions a single extraction pass on visual features of the given view, and Plug-and-Steer~\cite{plug}, which uses vision to route a stream from an audio separator. These systems process a given visual stream or a predefined set of views and do not study which camera to acquire from a prefix. VoxPivot instead commits to one camera at $t_0$ from the arrived prefix of the held camera.

\runin{Speaker tracking and view selection.} Tracking, view selection and active perception maintain speaker continuity under incomplete visual evidence or adapt sensors across viewpoints. Memory, enrollment and streaming models retain the designated speaker across turns~\cite{momuse,memo,personal,avOnlineAR,avDialogueStream} or switch targets online~\cite{avTap2Listen}, and REAL-2MIX evaluates identity faithfulness~\cite{real}. Related methods handle concealed mouths and silent intervals~\cite{avLipsConcealed,avUSEV}, model AV synchronization~\cite{syncRethink,syncInWild}, decouple identity from synchronization cues~\cite{avRethinkCues}, or assign speech to observed faces~\cite{dataAVA,asdTalkNet,asdLoCoNet,asdContext,asdTarget}. Across viewpoints, multi-camera and wearable datasets record speech from several views or a wearer's perspective~\cite{dataOulu,dataTragicTalkers,dataEasyCom}, lipreading fuses such views~\cite{viewLipreading} or compares frontal and profile input~\cite{viewProfile}, meeting systems switch cameras toward the active speaker~\cite{viewMeeting}, and sensor selection picks the subset of sensors that minimizes estimation error~\cite{viewSensorSel}. Localization covers where speakers are~\cite{viewEgocentricLoc,viewSpeakerLoc}, multi-camera tracking follows a target object~\cite{viewTracking}, and embodied agents~\cite{dataSoundSpaces,dataSoundSpaces2} move a receiver to improve separation~\cite{move,active}. However, meeting systems follow who speaks rather than which view helps extraction, view comparisons rank views offline, and receiver motion changes the acoustic mixture itself; VoxPivot instead holds the microphone and mixture fixed and predicts from the arrived prefix which view will improve the extraction of the designated speaker.

\section{Method}\label{sec:method}
VoxPivot separates online selection from offline supervision. Because the camera must be chosen before the suffix frames exist, a prefix policy predicts the signed margin between the two views from the arrived prefix. Because picture quality does not capture interference-dependent extraction errors, paired-view replay measures this margin after the decision time $t_0$ to supply training labels and test scores. A value analysis then characterizes when switching outperforms a fixed camera. As Fig.~\ref{fig:architecture} shows, the prefix policy in (a)--(c) runs online and observes only the mixture and the held camera at $t_0$, whereas paired-view replay in (d) runs offline for training and scoring.

\subsection{Problem Formulation}\label{sec:formulation}
To make a causal choice before acquisition, we restrict what is observed at the decision time $t_0$. Let $x$ be the monaural mixture of a designated speaker and an interferer, and let $z_F$ and $z_L$ be synchronized views of the designated speaker from front camera $F$ and side camera $L$. At $t_0$, the prefix policy observes $h=(x_{<t_0},z_{h_0,<t_0},h_0)$, where $x_{<t_0}$ is the arrived mixture, $h_0\in\{F,L\}$ is the held camera, and $z_{h_0,<t_0}$ is its arrived video. The policy sees the mixture and one camera, never both, and $h$ retains $h_0$ because an action can keep or switch the view. For mixture $i$, let $q_{ic}$ be the SI-SDRi of the designated speaker on the common suffix, the interval after $t_0$ that both views share, under camera $c\in\{F,L\}$, so a positive score improves on the microphone signal. The signed margin $d_i=q_{iL}-q_{iF}$ exists only after both suffix views are scored, and the policy aims to choose from $h_i$ alone the camera with the higher suffix score, maximizing the actor-balanced mean SI-SDRi. The per-mixture oracle serves only as a hindsight bound.\subsection{Prefix Policy}\label{sec:policy}
Because $d_i$ exists only in hindsight, a prefix policy $\pi$ predicts it at $t_0$ from causal statistics of $h_i$, mapping $h_i$ to an estimate $\hat d_i$ and selecting $\pi(h_i)=L$ if $\hat d_i>\tau$ and $F$ otherwise, with a threshold $\tau\geq0$ chosen on validation actors. Although the other camera is unseen at $t_0$, the prefix of a fixed view pair still reveals whether the held cue carries the target, since the band trajectories show how the interferer masks each band, the mouth trace shows how well the held angle exposes articulation, and their same-tick correlation tests whether held lip motion locks onto speech energy through interference. Decoding, mouth tracking and feature normalization use only samples before $t_0$. We split the prefix audio into blocks aligned to the video ticks and take the log-energy of five bands per block, whose mean, spread and mean absolute change give 15 audio statistics. For the visual stream, the motion trace $v_t$ is the mean absolute difference between consecutive grey mouth crops, summarized by its mean and spread. Five same-tick correlations between $v_t$ and the band energies together with the indicator $\mathbf1\{h_0=L\}$ complete the 23-dimensional $\phi(h)$ of Supp.~L. Actor IDs, clean speech, the alternative video, and the suffix duration are excluded from these online policy inputs.

For actor $a$, let $I_a$ hold the mixtures that have both view scores and an admissible prefix, one with a valid mouth track before $t_0$, for all compared policies. To keep actors with many mixtures from dominating the fit, we standardize $\phi(h)$ into $\tilde\phi(h)$ with actor-balanced training statistics and fit $\smash{\hat d=\beta_0+\beta^\top\tilde\phi(h)}$ on the training actors $\mathcal T$ by solving
\begin{equation}
 \min_{\beta_0,\beta}\ \sum_{a\in\mathcal T}\sum_{i\in I_a}\frac{\big(d_i-\beta_0-\beta^\top\tilde\phi(h_i)\big)^2}{|\mathcal T|\,|I_a|}+\lambda\|\beta\|_2^2 ,
 \label{eq:ridge}
\end{equation}
where $\lambda$ is the penalty weight and the intercept $\beta_0$ is not penalized. As $\lambda$ grows, $\beta$ shrinks to zero and the policy reduces to the training-selected camera. With only 24 parameters fitted on $\VPXActTrain$ training actors, the linear predictor limits speaker overfitting and costs one dot product at $t_0$. Paired-view replay, presented next, supplies a measured margin for every mixture in the training split.

\subsection{Paired-View Replay}\label{sec:replay}
Measured margins cannot come from picture quality, because changing only the interferer can flip the better camera while the target videos are held fixed. To measure the speech value of a view directly, paired-view replay runs the released Falcon extractor~\cite{falcon} offline with frozen weights on both views, restarting it at $t_0$ from the same initial state for each. Each call receives the shared suffix mixture and one video of the designated speaker, without clean speech or a speaker embedding. A binary indicator of the higher-scoring view would treat a near tie and a large failure alike, so replay keeps the signed margin $d_i$, which supplies training labels and test scores but never enters the policy input.

\subsection{Value Analysis}\label{sec:value}
Testing whether $\pi$ beats a strong fixed camera requires averaging over actors and weighting wrong choices by their margin magnitude. On a test roster $\mathcal E$ with $\mathcal E_+=\{a\in\mathcal E:|I_a|>0\}$, we weight eligible actors equally through
\begin{equation}
 \langle q\rangle_{\mathcal E} = \frac{1}{|\mathcal E_+|}\sum_{a\in\mathcal E_+}\frac{1}{|I_a|}\sum_{i\in I_a}q_i ,
 \label{eq:mean}
\end{equation}
where $q_i$ is the score of mixture $i$ under the evaluated camera assignment. We compare the best fixed camera $G=\max_{c}\langle q_{ic}\rangle_{\mathcal E}$, the learned prefix policy $P=\langle q_{i\pi(h_i)}\rangle_{\mathcal E}$, and the per-mixture oracle $O=\langle\max_{c} q_{ic}\rangle_{\mathcal E}$. Since $G$ is chosen in hindsight, we also report the training-selected camera $g_{\rm tr}$, fixed on the training actors. The gain is $P-G$, the captured share of the oracle headroom $O-G$ is $(P-G)/(O-G)$ when $O>G$, and the regret decomposes over mixtures as
\begin{equation}
 O-P=\langle |d_i|\,w_i\rangle_{\mathcal E},
\label{eq:regret}
\end{equation}
where $w_i\in\{0,1\}$ is one on a wrong decision with $d_i\neq0$. A policy can thus rank many near ties correctly yet lose quality on one large error, while erring on near ties costs little. With the front camera held, a positive threshold $\tau$ trades missed helpful switches for fewer harmful ones.

\platecol{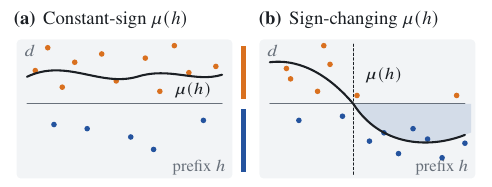}{value}{\textbf{Realized flips create headroom, and predictable sign changes create gain.} Conceptual illustration of the best prefix policy $B$, not of a learned policy. Realized signed margins $d$ (dots, orange for side better and blue for front better) take both signs in both panels, and the curve is the prefix-conditional mean $\mu(h)$ across observable prefixes. (a) $\mu(h)$ keeps one sign, so the best prefix policy is the best fixed camera and $B=G$. (b) $\mu(h)$ changes sign across prefixes, and switching where it is negative (shaded) lifts $B$ above $G$ using observable prefix cues.}
\plate{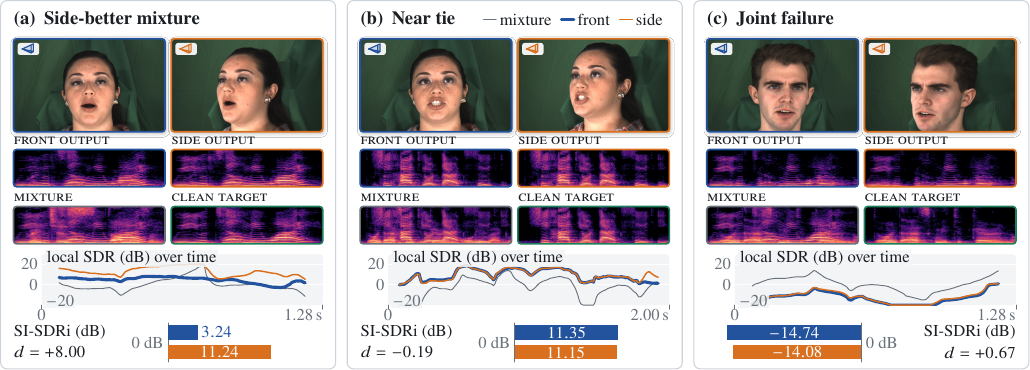}{case}{\textbf{Three pilot mixtures, three regimes.} Fixed-view outputs of frozen Falcon on full pilot utterances at 0\,dB input SIR, not VoxPivot decisions. Each panel shows the target's front and side frames, each camera's output, the mixture and clean target (0--6\,kHz, whole clip), local SDR in sliding 160\,ms windows for the mixture and both outputs, and SI-SDRi of both outputs on a shared scale with their signed margin $d$. (a) Target W009/003 with interferer M003/004, the example of Fig.~\ref{fig:architecture}, where the side view gains $\VPPilotCaseGain$\,dB. (b) Target W009/001 with interferer M003/002, a near tie. (c) Target M003/002 with interferer W009/003, where both outputs lie nearer the interferer than the target, so neither fixed view recovers the designated speaker from that mixture.}

As Fig.~\ref{fig:value} illustrates, even when realized margins $d_i$ take both signs across mixtures, a prefix policy beats the best fixed camera only where the prefix-conditional mean of $d$ changes sign. For an actor-balanced population of admissible mixtures with prefix-conditional mean $\mu(h)=\mathbb E[d\mid h]$, let $G$ and $O$ here denote population means rather than test means, and write $(\cdot)_+=\max(\cdot,0)$. A sign change means that $\mu(h)$ is positive for some prefixes and negative for others, not that one margin varies over time. The best prefix policy picks $L$ when $\mu(h)>0$, and its mean $B$ satisfies
\begin{equation}
 B-G=\mathbb E[\mu(h)_+]-(\mathbb E[d])_+,\quad G\leq B\leq O,
 \label{eq:prefixvalue}
\end{equation}
where $(\mathbb E[d])_+$ is the gain of the best fixed camera over the front view. If $\mu(h)$ keeps one sign across observable prefixes, the best prefix policy is a fixed camera and $B=G$ in Fig.~\ref{fig:value}a, whereas switching where $\mu(h)$ is negative lifts $B$ above $G$ in Fig.~\ref{fig:value}b. Convexity orders the three means, and the gap between $O$ and $B$ is the value of information that arrives after $t_0$, derived in Supp.~K. The population mean of any prefix policy, the learned one included, is at most $B$, yet this ordering neither bounds the mean on a finite test set nor implies that a learned policy beats $G$, so whether VoxPivot beats the best fixed camera is an empirical question.

\section{Experiments}

\subsection{Experimental Setup}
\begin{table}[t]\centering\footnotesize
\VPfit{\columnwidth}{12}{lrrrcrr}{%
\multirow{2}{*}{\textbf{Target clip}} & \multicolumn{3}{c}{\textbf{SI-SDRi (dB)}} & \multirow{2}{*}{\textbf{Side wins}} & \multicolumn{2}{c}{\textbf{Margin $d$ (dB)}}\\\cmidrule(lr){2-4}\cmidrule(l){6-7}
 & Front$\uparrow$ & Side$\uparrow$ & Oracle$\uparrow$ & & min & max\\\midrule
\VPMatrixRows
\bottomrule}
\caption{\textbf{Changing only the interferer flips the better view within five target clips} ($\VPflipsym$, $\min d<0<\max d$). Front, side and oracle are means over four interferers, and side wins are counted out of 4 mixtures per target clip and 32 mixtures overall.}\label{tab:matrix}
\end{table}

\runin{Datasets.} We evaluate all methods on MEAD~\cite{mead} using synchronized front and left-$30^\circ$ views with the frozen Falcon extractor~\cite{falcon}. The recorded matrix of Table~\ref{tab:matrix} pairs eight neutral target clips of actors M003 and W009 with four interferer clips of the other actor at $0$\,dB SIR, giving 32 mixtures scored on the window that the four mixtures of each target clip share. The pilot mixes each of those eight target clips with one interferer clip of the other actor at $-5$, $0$ and $+5$\,dB SIR into 24 full-utterance mixtures, and Fig.~\ref{fig:case} shows three of them. The speaker-disjoint set splits $\VPXActAll$ actors into $\VPXActTrain$ training, $\VPXActVal$ validation and $\VPXActTest$ test actors, with $\VPXPerActor$ mixtures per actor across $-5$, $0$, $+5$ and $+10$\,dB SIR, and its $\VPXClips$ test mixtures are scored on the suffix after $t_0$ with the front camera held, as detailed in Supp.~M. All mixtures add a recorded interferer clip digitally to a recorded target clip, and only the target video enters the extractor. Because the two views of a mixture share identical audio samples, their scores differ only through the visual stream.

\runin{Metrics.} Following~\cite{sdr}, we adopt SI-SDRi in dB as the primary metric and compute oracle regret by Eq.~\eqref{eq:regret}. Target confusion~\cite{metricConfusion} means that an output lies closer to the interferer than to the designated speaker. No test mixture has $|d|<0.01$\,dB, so accuracy counts correct decisions over all $\VPXClips$ test mixtures and separately over side-better and front-better ones. The harmful-switch rate is the share of all mixtures switched from front to side with a lower score, and we also report the share of a policy's own switches that are harmful. Gains are reported over always side, which is the best fixed camera. Intervals come from 2,000 paired bootstrap resamples of the test mixtures, and the spread across actor folds is reported separately as a standard deviation.

\runin{Baselines.} We compare VoxPivot against fixed cameras, adapted selectors, single-modality ridge controls and hindsight references. Adapted from TalkNet~\cite{asdTalkNet}, AV synchronization~\cite{syncInWild} and Plug-and-Steer~\cite{plug}, three selectors switch to the side view when active-speaker confidence, synchronization or visual routing confidence on the held prefix is low, and frozen Falcon then extracts from the selected view. These selectors adapt each cue to our prefix decision and are not comparisons with the original systems. Audio-only and visual-only controls fit Eq.~\eqref{eq:ridge} on one modality of the prefix. As diagnostic references that cannot be deployed, a true-SIR rule picks the camera that is better on average at the true input SIR of the mixture in training, and a per-clip rule picks the view with the higher mean over the other test mixtures of its target clip, while the per-mixture oracle bounds every one-view policy in hindsight.

\runin{Implementation details.} To test unseen-speaker generalization, we split actors before forming mixtures and independent of extraction scores. All utterances, views and encodings of an actor remain in one split, and serving as an interferer also counts as exposure. The $0.6$\,s prefix before $t_0$ holds 15 video frames at 25\,Hz and 9,600 audio samples at 16\,kHz in 15 blocks of 640 samples. A Hann-windowed 640-point Fourier transform yields band powers across 0, 500, 1,000, 2,000, 4,000 and 8,000\,Hz, transformed as $\log(1+\cdot)$, and mouth crops are resized to $32\times32$. We select $\lambda\in\{10^k\mid k=-4,\ldots,4\}$ in Eq.~\eqref{eq:ridge} by validation actor-macro SI-SDRi, tune $\tau$ on the validation split, and freeze all parameters before testing. Validation selects $\lambda=1$ and $\tau=0$, so the model switches when $\hat d>0$.

\begin{table*}[t]\centering\footnotesize
\VPfit{\textwidth}{22}{llrrrrrrrrrr}{%
\multirow{2}{*}{\textbf{Policy}} & \multirow{2}{*}{\textbf{Decides on}} & \multicolumn{3}{c}{\textbf{SI-SDRi (dB)}} & \multirow{2}{*}{\textbf{Recov.\,(\%)}$\uparrow$} & \multicolumn{3}{c}{\textbf{Accuracy (\%)}} & \multicolumn{3}{c}{\textbf{Switches to side}}\\\cmidrule(lr){3-5}\cmidrule(lr){7-9}\cmidrule(l){10-12}
 & & mean$\uparrow$ & gain$\uparrow$ & regret$\downarrow$ & & all$\uparrow$ & side-better$\uparrow$ & front-better$\uparrow$ & count & harm./all\,(\%)$\downarrow$ & harm./sw.\,(\%)$\downarrow$\\\midrule
\VPXMainRows
\bottomrule}
\caption{\textbf{VoxPivot leads every baseline that decides from the prefix.} Actor-macro means on $\VPXClips$ test mixtures of $\VPXActTest$ held-out actors, one view per output. Gain is over always side and $\Delta$ over audio-only ridge, and bold and underline mark the top two prefix policies.}\label{tab:main}
\end{table*}
\subsection{Interferer Flips and Main Results}\label{sec:results}

Changing only the interferer reverses the preferred camera for most target clips in the recorded matrix. Table~\ref{tab:matrix} shows that the side view wins $\VPMatWins$ of the 32 mixtures, yet the signed margin changes sign across interferers for the five marked target clips. For M003/002 and M003/003 the margin exceeds 1\,dB in both directions. A wrong choice can also lose the target, because on $\VPMatOneBad$ mixtures exactly one view yields an output closer to the interferer than to the target.

Static clip preferences miss these interferer-driven flips. Picking the camera with the higher mean across the three other interferers of the same clip averages $\VPMatLoo$\,dB, below the $\VPMatSide$\,dB of always side, because each large margin of a flipping clip is predicted from interferers with the opposite sign. Two clips, M003/002 and M003/003, supply $\VPMatHeadTwoShare\%$ of the $\VPMatHeadroom$\,dB headroom of the matrix, because the front view wins by more than 10\,dB for one interferer of each.

\platecol{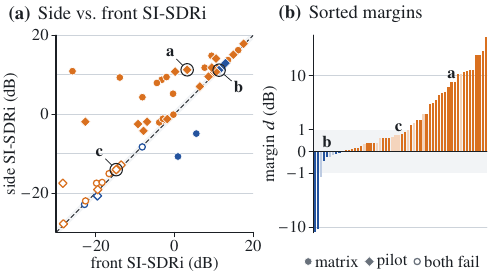}{pilot}{\textbf{Nearly half of the measured mixtures are near ties.} (a) Side against front SI-SDRi of frozen Falcon for the 32 matrix pairs (circles) and 24 pilot mixtures (diamonds), orange where the side view wins. Hollow marks fail under both views, and letters mark Fig.~\ref{fig:case}. (b) Sorted margins on a signed-log axis. The grey $\pm1$\,dB band holds 27 near ties, and only 9 favor the front view.}
\begin{table}[t]\centering\footnotesize
\VPfit{\columnwidth}{10}{lrrrrr}{%
\multirow{2}{*}{\textbf{Setting}} & \multicolumn{3}{c}{\textbf{SI-SDRi (dB)}} & \multirow{2}{*}{\textbf{Gain\,(dB)}$\uparrow$} & \multirow{2}{*}{\textbf{Recov.\,(\%)}$\uparrow$}\\\cmidrule(lr){2-4}
 & Best fixed & Policy & Oracle & & \\\midrule
\VPXRobustBodyRows
\bottomrule}
\caption{\textbf{VoxPivot keeps most of the headroom across folds, side cameras and decision times.} The policy is VoxPivot except in the audio-only row, each setting has its own best fixed camera and oracle, and fold rows give mean $\pm$ std over six folds.}\label{tab:robust}
\end{table}

The pilot shows why a large single-mixture win can coexist with narrow mean headroom over a strong fixed camera, the regime of Fig.~\ref{fig:value}a. In Fig.~\ref{fig:case}a, the side view gains $\VPPilotCaseGain$\,dB for target W009/003 at $0$\,dB SIR, yet the per-mixture oracle exceeds the side camera by only $\VPPilotGap$\,dB across all 24 pilot mixtures, and Table~S15 keeps this headroom at most $\VPSliceMax$\,dB in every SIR and actor subset. Fig.~\ref{fig:pilot} shows why, since $\VPPilotNearTie$ of the 24 pilot margins lie under 1\,dB and only 3 favor the front view. In Fig.~\ref{fig:case}c both outputs lie closer to the interferer than to the target, so a positive margin can rank two failed outputs. Isolated cases thus overstate the value of switching across mixtures.

Comparing VoxPivot with the controls and hindsight rules of Table~\ref{tab:main} isolates what drives this gain. Every adapted selector and single-modality control gains at most $\VPXBestOther$\,dB over always side, or $\VPXBestOtherRec\%$ of the headroom, because single-modality controls observe the mixture or the mouth motion alone, and adapted selectors score held-view confidence without modeling the other view. The interference level alone explains little of the margin. The mean training margin falls from $\VPXSirTrainLow$\,dB at $-5$\,dB SIR to $\VPXSirTrainHigh$\,dB at $+10$\,dB, yet a rule that reads the true SIR gains only $\VPXSirRuleGain$\,dB, and VoxPivot exceeds it at every SIR by $\VPXSirMinDiff$ to $\VPXSirMaxDiff$\,dB in Table~S20. Even the hindsight per-clip rule, which reads test scores of the same clip under other interferers, gains only $\VPXRuleGain$\,dB and falls below always side on the recorded matrix, so VoxPivot draws on mixture-specific AV cues beyond the clip identity and input level that these two rules read.

VoxPivot recovers most of the headroom while acquiring one view at a time. In Table~\ref{tab:main}, it reaches $\VPXVox$\,dB with $\VPXRegret$\,dB of regret to recover $\VPXRecover\%$ of the headroom, with $\VPXAccSide\%$ accuracy on side-better and $\VPXAccFront\%$ on front-better mixtures. Against the audio-only control, which reads the same prefix audio with the same front camera held, VoxPivot adds $\VPXDiffAudio$\,dB and cuts harmful switches from $\VPXAudioHarm$ to $\VPXHarmful$, a $\VPXHarmCut\%$ relative reduction. A fixed threshold in Table~\ref{tab:ablation} lowers its harmful switches further. In our implementation, the prefix features and the decision add $\VPXLatAdd$\,ms to the $\VPXLatFixed$\,ms extraction call, whereas streaming and processing both suffix views takes $\VPXLatFusion$\,ms and doubles the video bandwidth from $\VPXMbpsOne$ to $\VPXMbpsTwo$\,Mbps.

\begin{table}[t]\centering\footnotesize
{\footnotesize(a) Performance}\par
\VPfit{\columnwidth}{6}{lrrr}{%
\textbf{Variant} & \textbf{Dims} & \textbf{SI-SDRi\,(dB)}$\uparrow$ & \textbf{$\Delta$ [95\% CI]}\\\midrule
\VPXAblRows
\bottomrule}
\par\vspace{1pt}{\footnotesize(b) Switching}\par
\VPfit{\columnwidth}{6}{lrrr}{%
\textbf{Variant} & \textbf{Switch count} & \textbf{Harm/all\,(\%)}$\downarrow$ & \textbf{Harm/switch\,(\%)}$\downarrow$\\\midrule
\VPXAblBRows
\bottomrule}
\caption{\textbf{Every change lowers SI-SDRi, and misaligned mouth frames cost most.} A higher switching threshold lowers the harmful-switch rate at a small cost in SI-SDRi.}\label{tab:ablation}
\end{table}
\runin{Reliability.} The gain holds across resampled mixtures, held-out actors and the range of the prediction. Paired bootstrap intervals for Table~\ref{tab:main} place the gain over the best fixed camera in $[\VPXCIFixedLo,\VPXCIFixedHi]$\,dB and the gain over the audio-only control in $[\VPXCIAudioLo,\VPXCIAudioHi]$\,dB. Rotating the held-out actor pair over the $\VPXActAll$ actors in six folds in Table~\ref{tab:robust} gives a gain of $\VPXFoldGain\pm\VPXFoldGainSd$\,dB and $\VPXFoldAcc\pm\VPXFoldAccSd\%$ accuracy, and no fold gains less than $\VPXFoldMinGain$\,dB. In every fold VoxPivot also leads the TalkNet-style, Sync-style and single-modality policies of Table~S18, exceeding the audio-only control by $\VPXFoldAudioDiffLo$ to $\VPXFoldAudioDiffHi$\,dB, showing a consistent benefit from mouth cues across the held-out actor pairs. Across ten bins of $\hat d$, the mean measured margin rises from bin to bin, and switches occur only in bins with $\hat d>0$ and on $\VPXBinZero\%$ of the bin that straddles zero, so $\hat d$ orders mixtures by their margin.
\subsection{Ablation Study}\label{sec:ablation}

Every change to the policy lowers SI-SDRi in Table~\ref{tab:ablation} with a paired interval that excludes zero. Among the input features, removing the 15 audio statistics costs $\VPXAudioDrop$\,dB, against $\VPXMotionDrop$\,dB for the two motion statistics and $\VPXJointDrop$\,dB for the five joint correlations. Removing the audio statistics keeps the joint correlations, which still read the band energies, so this variant stays above the $\VPXVisualSi$\,dB of the visual-only control, and removing the motion statistics likewise keeps the mouth trace inside those correlations. Shuffling the arrived mouth frames against fixed audio alters both the motion statistics and their audio alignment and costs $\VPXShuffleDrop$\,dB, more than removing any feature group, so corrupted mouth timing misleads the policy rather than merely withholding a cue. The held-camera indicator is constant under the front-held protocol, so the table omits it. For paired-view replay, training on the binary better-view label instead of the signed margin lowers SI-SDRi by $\VPXBinaryDrop$\,dB, consistent with Eq.~\eqref{eq:regret} because sign supervision weights near ties and large reversals equally. For the value analysis, a fixed threshold $\tau=0.25$\,dB on the same fit cancels $\VPXThrCancel$ switches, of which $\VPXThrCancelHarm$ are harmful, cutting harmful switches from $\VPXFullHarm\%$ to $\VPXThrHarm\%$ of all mixtures at a $\VPXThrDrop$\,dB cost. SI-SDRi also stays above $\VPXLamRangeLo$\,dB for $\lambda$ from $10^{-2}$ to $10^{2}$, and a two-layer perceptron with $\VPXMlpParams$ parameters reaches $\VPXMlpSi$\,dB, slightly below the 24-parameter ridge, so the lightweight linear predictor suffices in this setting.

\subsection{Sensitivity and Analysis}
\runin{Decision time.} Table~\ref{tab:robust} scores each decision time on its own suffix, and VoxPivot beats the best fixed camera of that suffix at every listed time. Regret falls from $\VPXMinTRegret$\,dB at $t_0=0.2$\,s and $\VPXMidTRegret$\,dB at $0.3$\,s to $\VPXRegret$\,dB at $0.6$\,s and reaches only $\VPXLongTRegret$\,dB at $1.2$\,s in Table~S14, while harmful switches fall from $\VPXShortHarm\%$ at $0.3$\,s to $\VPXFullHarm\%$ at $0.6$\,s and $\VPXLongHarm\%$ at $1.0$\,s. A $0.6$\,s prefix keeps most of the attainable gain while committing early in the utterance.

\runin{Side camera and extractor.} Trained with the left-$30^\circ$ camera and applied to new actors filmed by the left-$60^\circ$ camera of MEAD, VoxPivot exceeds the audio-only selector by $\VPXZeroOverAudio$\,dB without calibration. Calibration on independent $60^\circ$ data, which the audio-only selector also receives, lifts its gain to $\VPXWideGain$\,dB or $\VPXWideRec\%$ of the headroom in Table~\ref{tab:robust}, $\VPXWideOverAudio$\,dB above that selector. With the selector retrained for AV-SepFormer or SEANet, VoxPivot exceeds the audio-only selector by $\VPXSepOverAudio$ and $\VPXSeaOverAudio$\,dB in Table~S26. In Table~S27, stronger selectors confirm that the gain comes from the AV cues, since an audio temporal model stays below VoxPivot at $\VPXTempAudioSi$\,dB with $\VPXTempAudioHarm$ harmful switches, while a small AV temporal model reaches $\VPXTempAvSi$\,dB with $\VPXTempAvHarm$.

\runin{New recordings.} In new sessions with mild to strong reverberation or partial mouth occlusion, VoxPivot ranks above both the fixed camera and the audio-only selector in every condition of Table~S30. In continuous conversations of real speakers, it lowers the word error rate of the target from $\VPXWerFixed\%$ for the training-selected camera and $\VPXWerAudio\%$ for the audio-only selector to $\VPXWerVox\%$, and identity errors over $\VPXIdEvents$ events from $\VPXIdFixed\%$ and $\VPXIdAudio\%$ to $\VPXIdVox\%$ in Table~S31.

\platecol{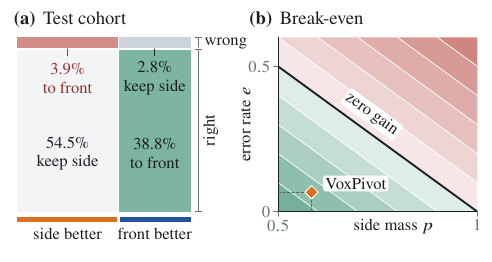}{breakeven}{\textbf{Under equal margins, a prefix policy beats the best fixed camera below the line $e=1-p$.} (a) VoxPivot on the $\VPXClips$ test mixtures relative to the fixed side camera, by better camera (columns) and decision correctness (rows), as shares of all mixtures. Green and red mark moves to the front camera that help or hurt, and grey cells keep the fixed-side score. (b) Theoretical gain over the best fixed camera, side for $p>0.5$, in units of the common margin, $1-p-e$, over the side mass $p$ and a symmetric error rate $e$ (bands of $0.1$). The diamond marks VoxPivot at $p=\VPXSideFrac$ and symmetric error rate $e=\VPXErr\%$.}

\runin{Break-even analysis.} As Fig.~\ref{fig:breakeven} shows, a policy beats the best fixed camera only if helpful selections of the minority view outweigh wrong departures from the majority view. Let $p>0.5$ be the share of side-better mixtures, and let $r_F$ and $r_L$ be the conditional accuracies when front and side are better. Relative to always side, a policy gains on front-better mixtures assigned to front and loses on side-better ones assigned to front, so its expected advantage is $(1-p)r_F m_F-p(1-r_L)m_L$, where $m_F$ and $m_L$ are the mean margin magnitudes over these two decision subsets, derived in Supp.~H. With equal margins $m_F=m_L$ and a symmetric error rate $e=1-r_F=1-r_L$, this advantage is positive if and only if $e<1-p$, the line in Fig.~\ref{fig:breakeven}b, and the policy recovers a share $1-e/(1-p)$ of the headroom. The side-better and front-better classes of the test cohort have nearly equal mean margins, $+\VPXCohLD$ and $-\VPXCohFD$\,dB, which motivates this approximation. At $p=\VPXSideFrac$ and an error rate of $\VPXErr\%$, the approximation predicts $\VPXRecoverPred\%$, below the measured $\VPXRecover\%$. Eq.~\eqref{eq:regret} accounts for the gap exactly, because the $\VPXWrongN$ wrong decisions of VoxPivot, $\VPXHarmful$ harmful switches and $\VPXMissed$ missed ones, average $\VPXWrongMean$\,dB of margin magnitude against $\VPXMarginMean$\,dB over all test mixtures, so errors fall on near ties, where a wrong choice costs little.

\section{Conclusion}
\begingroup\parfillskip=0pt
VoxPivot selects a camera before acquisition for AV target speech extraction. Paired-view replay trains a causal prefix policy that recovers most oracle headroom on held-out actors, with consistent gains across folds and extractors and fewer harmful switches than the audio-only ridge selector. The analysis distinguishes view reversals from predictable gains: beating the best fixed camera requires the prefix-conditional mean quality margin to take both signs.\par\endgroup

\VPgridoff
\section*{LLM Usage Statement}
The authors conceived the research question, designed the method and every experiment, made all research decisions, and checked every number against the result files. Under their direction, the LLM-based assistants Claude, Codex, Gemini and ChatGPT served only as tools to polish the language. The authors take full responsibility for the content.\par
{\small\bibliographystyle{ieeenat_fullname}\bibliography{references,context}}
\end{document}


\maketitlesupplementary
This supplement establishes when and why choosing a camera from an arrived prefix improves target speech extraction over the best fixed camera without future or speaker leakage. Sections A and B use the two-actor pilot to show why evaluation must benchmark against the best fixed camera and regress continuous signed margins instead of binary wins. To prevent leakage, Sections C to E define the causal prefix boundary at decision time $t_0$, pre-mix speaker-disjoint splits, and suffix-matched reference policies, complemented by single-modality controls and post-decision record audits in Sections I and J. Sections F to H and K connect margin-weighted regret and break-even conditions to the population ordering $G\leq B\leq O$, and Section L specifies the causal 23-statistic ridge predictor. Sections M to Q then evaluate unseen-speaker generalization across the 12-actor cohort in M, camera angles and decision times in N, actor folds and serving cost in O, other extractors and selectors in P, and degraded or conversational sessions in Q. Numbers without the prefix S refer to figures, tables, and equations in the main paper.

\pagehead{Fixed Views Leave Narrow Headroom}{On the 24-mixture two-actor pilot, changing only the visual input swings frozen Falcon by more than 3\,dB while leaving $\VPPilotGap$\,dB of oracle headroom above the side camera}
\exhibit{1}{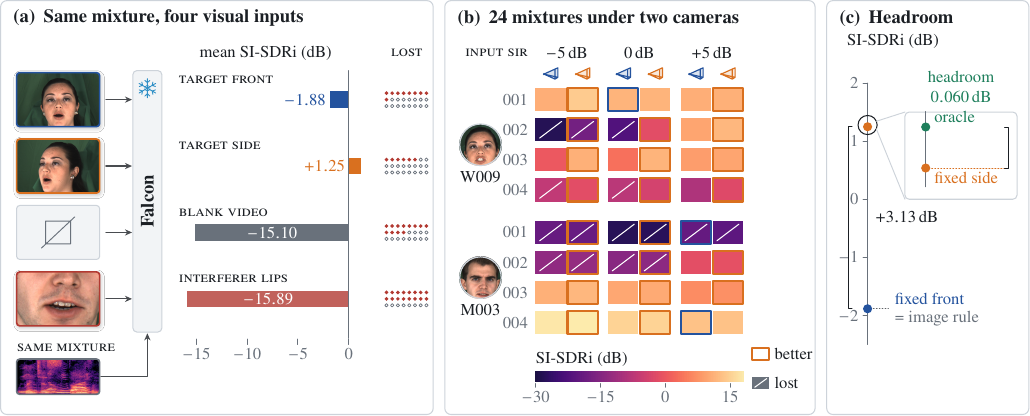}{S1}{\textbf{Visual input drives frozen Falcon on the 24-mixture MEAD pilot, leaving $\VPPilotGap$\,dB of oracle headroom.} (a) One mixture reaches frozen Falcon under four visual inputs, shown for target W009/003. Bars report mean SI-SDRi over all 24 mixtures, and red dots count mixtures with target confusion, where the output lies closer to the interferer than to the target. (b) Front and side scores for each of the 24 mixtures, with the higher-scoring view outlined and target confusion marked by a slash. (c) The fixed front camera, which the image-quality rule always selects, trails the side camera by 3.13\,dB, whereas the per-mixture oracle exceeds the side camera by only $\VPPilotGap$\,dB.}

On the 24-mixture two-actor pilot, changing only the visual input moves frozen Falcon by more than 3\,dB, yet the per-mixture oracle exceeds the side camera by only $\VPPilotGap$\,dB. This narrow oracle headroom substantiates Fig. 5 by showing how large single-mixture gains can coexist with a strong fixed camera and why image quality cannot supervise camera selection. Figure S1 mixes eight target clips of MEAD actors M003 and W009 with one interferer clip of the other actor at $-5$, $0$, and $+5$\,dB signal-to-interference ratio (SIR), feeding identical audio to frozen Falcon with the target's front view, the target's side view, a blank video, and the interferer's lips. Because the monaural mixture is identical across these four passes, every difference in scale-invariant signal-to-distortion ratio improvement (SI-SDRi) comes from the video stream, with the blank video and the interferer's lips driving SI-SDRi far below zero. An image-quality rule picks the front view on all 24 mixtures and reaches $\VPPilotFront$\,dB, trailing the side camera at $\VPPilotSide$\,dB by 3.13\,dB, whereas the per-mixture oracle reaches $\VPPilotOracle$\,dB and leaves only $\VPPilotGap$\,dB of headroom above the best fixed camera.

These pilot findings set three rules of the evaluation protocol used throughout the main paper. Every selector is benchmarked against the best fixed camera instead of the front camera, because comparing against a view that trails by 3.13\,dB would credit a static camera preference as online adaptation. Because the pilot oracle scores full utterances whereas an online selector commits at decision time $t_0$, the cohort protocol scores fixed cameras, prefix policies, and the per-mixture oracle on the same common suffix after $t_0$. All cohort means also use the actor-balanced mean of Eq. (2), so actors with more mixtures cannot dominate aggregate scores. The pilot waveforms of Section B show next why a binary ranking of two views can hide extraction failures.

\pagehead{Margin Sign Hides Extraction Failure}{Pilot waveform projections show that a positive margin can rank two target-confused outputs and that binary sign labels overweight near ties}
\exhibit{1}{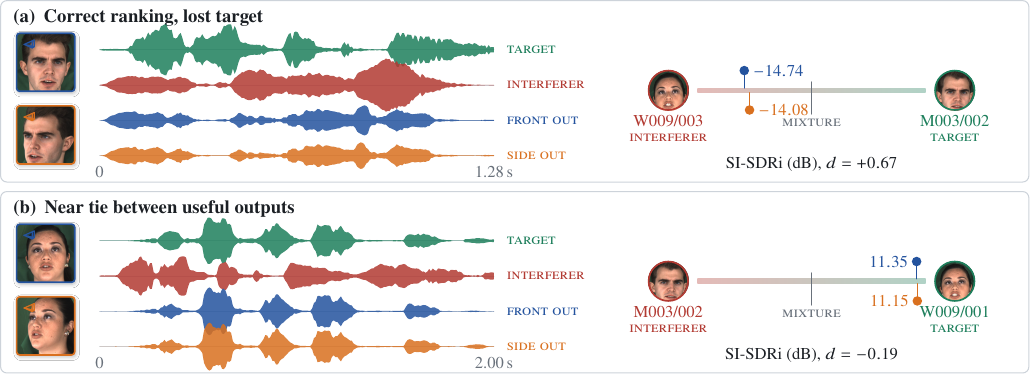}{S2}{\textbf{Positive margins can rank two failed outputs or reflect a near tie at 0\,dB SIR.} Peak waveform envelopes are plotted at a common gain for frozen Falcon, where the interferer equals the mixture minus the clean target. On the right, each output sits between the interferer and the target by the target share of its least-squares projection, placing the mixture at the midpoint. (a) The side camera ranks higher, yet both outputs suffer target confusion on the interferer side. (b) Both outputs recover the target and differ by only 0.19\,dB.}

Ranking two cameras by the sign of their margin neither guarantees recovering the target speech nor separates target-confused failures from near ties. This property motivates regressing the continuous signed margin in Eq. (1), weighting wrong decisions by margin magnitude in Eq. (3), and reporting absolute SI-SDRi and target confusion alongside ranking accuracy in Table 2 and Fig. 4. Figure S2 compares front and side outputs at a common gain through their least-squares projections between the interferer and the clean target, and in Figure S2a the side camera exceeds the front camera by $\VPPilotCaseBothBad$\,dB even though both outputs lie closer to the interferer than to the target. Because a positive margin can rank two target-confused outputs, every admissible mixture stays in the evaluation denominator, as discarding failed extractions would inflate selection accuracy.

Near ties create the complementary risk that binary supervision treats negligible score differences like large camera reversals. In Figure S2b, both views recover the designated speaker and the side view trails the front view by only $\VPPilotCaseHarmAbs$\,dB. A classifier trained only on the binary better-view label penalizes an error on this $\VPPilotCaseHarmAbs$\,dB near tie as heavily as a multi-decibel target loss, which explains why binary supervision underperforms continuous signed-margin regression in Table 4. Pairing margin-weighted regret with harmful-switch counts captures these unequal error costs, provided the online decision itself observes nothing beyond the causal boundary defined next.

\pagehead{Decisions Read Only the Causal Prefix}{At decision time $t_0=0.60$\,s, every prefix feature and camera choice uses only audio samples 0 to 9,599 and held-camera frames 0 to 14}
\exhibit{1}{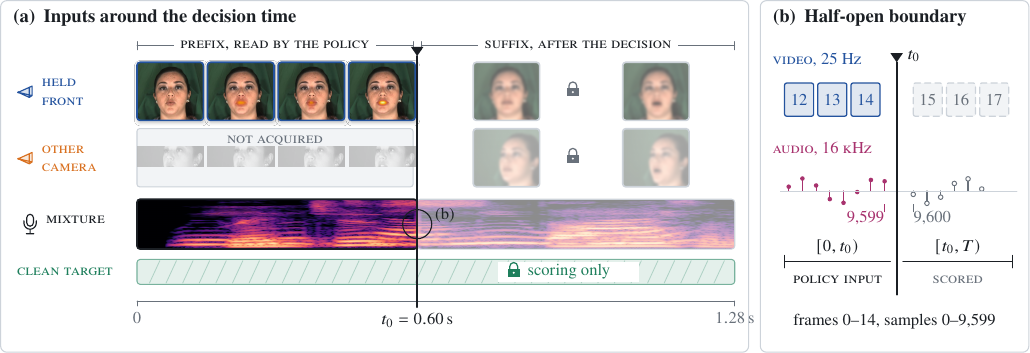}{S3}{\textbf{Causal prefix boundary at $t_0=0.60$\,s on the pilot mixture of Fig. 2.} (a) Online selection reads only the arrived mixture and the held front camera up to $t_0$, while the side camera stays unacquired, suffix frames remain unseen, and the clean target serves only for offline scoring. (b) Zero-based video frames 0 to 14 and audio samples 0 to 9,599 form the arrived prefix $[0,t_0)$, and the common suffix starts at frame 15 and sample 9,600. Orange highlights mouth motion within the prefix.}

Every online decision at $t_0=0.60$\,s reads only the arrived monaural mixture and the held camera stream within $[0,t_0)$, preventing future or cross-view leakage. Following Fig. 2, the arrived prefix $h$ contains the first 15 video frames at 25\,Hz, with zero-based indices 0 to 14, and the first 9,600 audio samples at 16\,kHz, with indices 0 to 9,599. Figure S3 shows this boundary, where the common suffix starts at frame 15 and sample 9,600, and Table S1 lists what the policy may read at $t_0$.

Causality also governs preprocessing because face cropping, mouth tracking, and feature standardization run solely on the arrived prefix. Smoothing face boxes over a full clip or normalizing features with utterance-wide statistics would leak post-$t_0$ frames into $[0,t_0)$ even when frame indices stop at 14, so the pipeline excludes both operations. Replacing the suffix after $t_0$ therefore leaves $\phi(h)$ and the selected camera $\pi(h)$ unchanged by construction. All main experiments hold the front camera at $t_0$ with $h_0=F$ on the same common suffix, while holding the side camera changes only the action counts in Table S24 and speaker isolation follows next.

\begin{table}[H]
{\footnotesize\begin{tabularx}{\linewidth}{@{}>{\raggedright\arraybackslash}p{.23\linewidth}>{\raggedright\arraybackslash}X>{\raggedright\arraybackslash}X@{}}\toprule Item & Available to the policy & Role in the study\\\midrule
Arrived mixture and held view & Yes, up to $t_0$. & Every policy statistic is computed from this prefix.\\
Other view and future frames & No. & The extractor receives the selected view after the decision, and paired-view replay scores both views offline.\\
Clean reference and suffix scores & Training and evaluation only. & Test-time decisions never read reference signals or suffix scores.\\
Actor label and mixture order & Split bookkeeping only. & Excluding identity keeps the policy from memorizing speakers.\\\bottomrule\end{tabularx}\par}
\tname{S1}{Visibility of signals and metadata at decision time $t_0$ under the causal prefix protocol.}
\end{table}

\pagehead{Pre-Mix Splits Prevent Speaker Leakage}{Assigning actors to splits before forming mixtures keeps every test speaker unseen in both designated-speaker and interferer roles}
\exhibit{1}{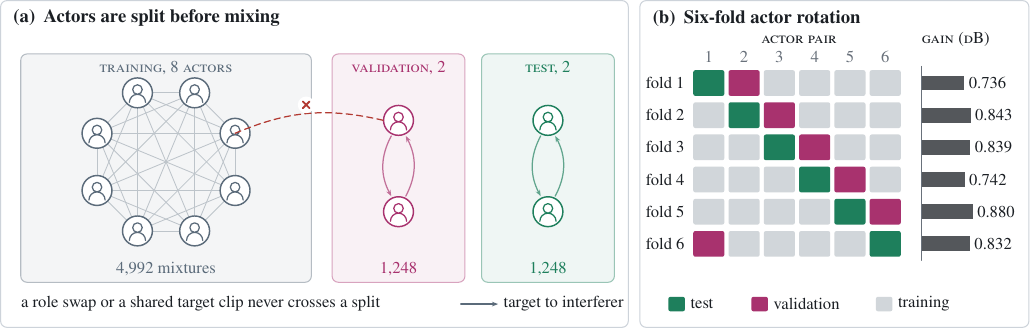}{S4}{\textbf{Pre-mix speaker-disjoint split and six-fold rotation.} (a) Every actor enters a single split before mixing, and designated speakers and interferers are paired strictly within that split so no voice crosses splits in either role. (b) Across the six-fold actor rotation of Table S18, each fold tests one held-out actor pair and validates on the next, and VoxPivot beats the training-selected camera $g_{\rm tr}$ in every fold.}

Assigning every actor to a single split before forming any mixture prevents speaker leakage across both designated-speaker and interferer roles. Under the unseen-speaker protocol of Tables 2 and 3, Figure S4 pairs designated speakers and interferers strictly within the same split. An actor heard as an interferer in training or validation therefore never reappears in either role at test time, and all camera views, utterances, and SIR levels of an actor inherit its split. Table S9 reports the actor and mixture counts per split, and Table S2 summarizes the pre-mix split records.

\begin{table}[H]
{\footnotesize\begin{tabularx}{\linewidth}{@{}>{\raggedright\arraybackslash}p{.25\linewidth}>{\raggedright\arraybackslash}X@{}}\toprule Record & Contents\\\midrule
Actor inventory & Actor ID, source files, available camera views and inclusion status.\\
Assignment & Split rule, split membership and exclusion reasons, all fixed without extraction scores.\\
Source units & Utterance ID, source file, speaker role, source timestamps and camera view.\\
Mixing list & Designated speaker and interferer of each mixture, crop timestamps, SIR and scaling gains.\\
Coverage & Counts of eligible and scored actors, source clips, mixtures and excluded prefixes per split.\\\bottomrule\end{tabularx}\par}
\tname{S2}{Audit records fixing speaker-disjoint splits and mixtures before extraction.}
\end{table}

Actor-balanced averaging and score-free eligibility prevent repeated source clips or post-hoc filtering from biasing evaluation. Because mixtures sharing a target clip reuse its visual prefix and role swaps reuse source audio, Eq. (2) averages within each actor first so every eligible actor receives equal weight. A scheduled mixture enters the cohort whenever its designated speaker has a valid mouth track before $t_0$, a prefix check that reads no extraction score and hands all admissible mixtures to the shared-suffix baselines below.

\pagehead{Suffix Baselines Isolate Dynamic Gains}{Comparing every prefix selector against training-selected, best fixed, per-clip, and oracle references on the same suffix isolates mixture-specific adaptation}
\exhibit{1}{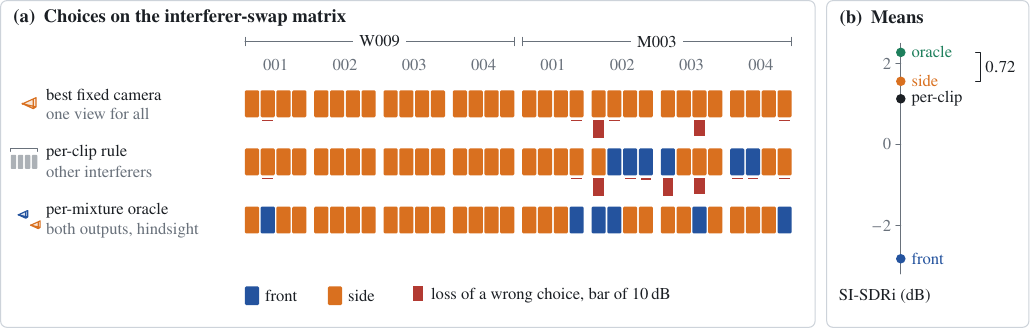}{S5}{\textbf{Reference policies on the 32-mixture interferer-swap matrix of Table 1.} (a) Camera choices of the best fixed camera, the hindsight per-clip rule, and the per-mixture oracle across each target clip and interferer, with the SI-SDRi lost by each wrong choice shown below. (b) Mean SI-SDRi of each reference, where the per-clip rule trails always side because static clip preferences miss interferer-driven flips.}

Scoring static, clip-level, and hindsight references on the same common suffix isolates mixture-specific adaptation from global camera preference and static head pose. In Tables 1 to 3, the best fixed camera $G=\max_{c\in\{F,L\}}\langle q_{ic}\rangle_{\mathcal E}$ applies the camera with the higher actor-balanced test mean, whereas the deployable training-selected camera $g_{\rm tr}=\arg\max_{c\in\{F,L\}}\langle q_{ic}\rangle_{\mathcal T}$ freezes that choice on the training actors $\mathcal T$ with exact ties broken toward front. Both select the side camera on the main test split, so the two fixed references coincide. On the 32-mixture interferer-swap matrix in Figure S5, even the hindsight per-clip rule reaches only $\VPMatLoo$\,dB against $\VPMatSide$\,dB for always side because interferer flips reverse a clip's better view, and Table S3 summarizes the shared-suffix comparisons.

\begin{table}[H]
{\footnotesize\begin{tabularx}{\linewidth}{@{}>{\raggedright\arraybackslash}p{.30\linewidth}>{\raggedright\arraybackslash}p{.29\linewidth}>{\raggedright\arraybackslash}X@{}}\toprule Comparison & Source of the action & Purpose\\\midrule
Training-selected camera & Training actors $\mathcal T$ & Tests whether a global camera preference transfers to unseen actors.\\
Best fixed camera $G$ & Test set, one orientation & Strongest single camera on the test actors.\\
VoxPivot against oracle $O$ & Prefix against both views & Measures the remaining regret $O-P$.\\
Keep against switch & Held camera $h_0$ against $\pi(h_i)$ & Counts helpful, harmful and neutral switches.\\\bottomrule\end{tabularx}\par}
\tname{S3}{Reference comparisons evaluated on the same common suffix and designated speaker.}
\end{table}

Every prefix baseline in Table 2 follows this same one-stream suffix protocol with $h_0=F$. The TalkNet-style, Sync-style, and Plug-and-Steer-style selectors score active-speaker, audio-visual synchronization, or visual-routing confidence on the arrived prefix $(x_{<t_0},z_{F,<t_0})$, switch to the side camera when held-view confidence is low, and pass the selected suffix view to the same frozen Falcon extractor. Exact suffix ties incur zero regret, and because no test mixture has $|d|<0.01$\,dB, accuracy covers all $\VPXClips$ test mixtures before errors are weighted by margin magnitude.

\pagehead{Margin-Weighted Errors Govern Regret}{Every policy's actor-balanced mean SI-SDRi equals the per-mixture oracle mean minus the margin-weighted regret of its wrong camera choices}
\exhibit{1}{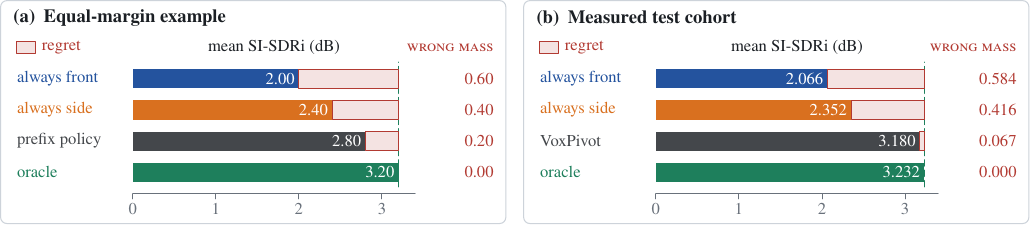}{S6}{\textbf{Policy means equal the per-mixture oracle mean minus margin-weighted regret.} (a) Synthetic equal-margin example with side-better share $p=\VPSideFrac$, margin magnitude $m=\VPMargin$\,dB, and $\VPAccuracy\%$ accuracy in each group. (b) Measured $\VPXClips$-mixture test cohort of Table 2. Shaded bars show oracle regret, and the right column reports wrong-choice mass.}

Under the value decomposition of Eq. (3), the actor-balanced mean SI-SDRi $P$ of any one-view policy equals the per-mixture oracle mean $O$ minus the margin-weighted regret of its wrong choices,
\begin{equation}
 O-P=\big\langle |d_i|\,\mathbf{1}\{\pi(h_i)\text{ selects the lower score}\}\big\rangle_{\mathcal E},
 \label{sx:regret}
\end{equation}
where $\langle\cdot\rangle_{\mathcal E}$ is the actor-balanced mean of Eq. (2) and exact ties incur zero regret. Figure S6a and the upper block of Table S4 illustrate this accounting on a synthetic equal-margin example with $O=\VPOracle$\,dB, common margin magnitude $m=\VPMargin$\,dB, and side-better share $p=\VPSideFrac$. Always choosing front errs on mass $p$ and loses $pm=\VPFrontRegret$\,dB to reach $\VPFront$\,dB, whereas always choosing side errs on mass $1-p$ and loses $(1-p)m=\VPSideRegret$\,dB to reach $G=\VPSide$\,dB, leaving $\VPHeadroom$\,dB of oracle headroom.

\begin{table}[H]
\data{lrrr}{\toprule Policy & Wrong mass & Regret (dB) & Mean (dB)\\\midrule
\multicolumn{4}{@{}l}{\emph{Equal-margin example ($p=\VPSideFrac$, $m=\VPMargin$\,dB, accuracy $\VPAccFrac$)}}\\
Always front & $\VPFrontErr$ & $\VPFrontRegret$ & $\VPFront$\\
Best fixed camera (side) & $\VPSideErr$ & $\VPSideRegret$ & $\VPSide$\\
Prefix policy & $\VPMethodErr$ & $\VPMethodRegret$ & $\VPMethod$\\
Oracle & $\VPOracleErr$ & $\VPOracleRegret$ & $\VPOracle$\\\midrule
\multicolumn{4}{@{}l}{\emph{Measured on the test actors}}\\
\VPXMeasuredSFourRows\bottomrule}
\tname{S4}{Oracle regret and mean SI-SDRi in the equal-margin example and on the test split of Table 2.}
\end{table}

In that synthetic example, a prefix policy with $\VPAccuracy\%$ accuracy in both groups errs on mass $\VPMethodErr$, loses $\VPMethodRegret$\,dB of regret, and reaches $P=\VPMethod$\,dB, gaining $\VPGain$\,dB over always side to recover $\VPCapture\%$ of the $\VPHeadroom$\,dB headroom. On the measured test cohort in Figure S6b and the lower block of Table S4, always side loses $\VPXSideRegret$\,dB on wrong mass $\VPXWrongMassSide$, whereas VoxPivot errs on a mass of only $\VPXWrongMassVox$ at $\VPXAcc\%$ accuracy and incurs $\VPXRegret$\,dB of regret to reach $\VPXVox$\,dB, recovering $\VPXRecover\%$ of the $\VPXHeadroom$\,dB headroom. Because shifting $O$ moves every policy mean equally, the headroom $O-G$, the net gain $P-G$, and the recovered share $(P-G)/(O-G)$ depend solely on wrong-choice masses and margin magnitudes, which next decompose relative to always side.

\pagehead{Helpful Front Selections Drive Net Gain}{Relative to always side, net gain equals the margin gained on front-better mixtures assigned to front minus the margin lost on side-better mixtures assigned to front}
\exhibit{1}{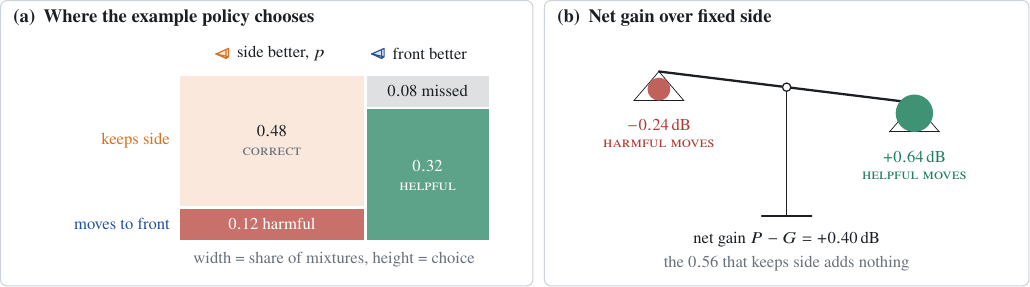}{S7}{\textbf{Action accounting relative to always side in the synthetic equal-margin example.} (a) Joint probability masses by better view across columns and selected view across rows. (b) Relative to always side, helpful front selections add $\VPHelpful$\,dB and harmful front selections subtract $\VPHarmAbs$\,dB, giving a net gain of $\VPGain$\,dB.}

Relative to always side, a one-view policy changes the suffix score only where it selects the front camera, matching the test decomposition in Fig. 6a. Figure S7 splits the synthetic equal-margin example of Table S4 with $p=\VPSideFrac$, $m=\VPMargin$\,dB, and $\VPAccuracy\%$ accuracy per group. The policy keeps side on $\VPSideFrac\times\VPAccFrac=\VPFracSS$ and selects front on $\VPFracSF$ when side is better, while selecting front on $\VPFracFF$ and keeping side on $\VPFracFS$ when front is better.

\begin{table}[H]
\data{lrrr}{\toprule Relation to fixed side & Mass & Effect per move (dB) & Contribution (dB)\\\midrule
Helpful move to front & $\VPFracFF$ & $+\VPMargin$ & $+\VPHelpful$\\
Harmful move to front & $\VPFracSF$ & $-\VPMargin$ & $-\VPHarmAbs$\\
Same action as fixed side & $\VPSameFrac$ & $\VPOracleRegret$ & $\VPOracleRegret$\\\bottomrule}
\tname{S5}{Expected contribution of each subset relative to always side in the equal-margin example.}
\end{table}

Table S5 shows that only the $\VPChangedFrac$ mass assigned to front alters the score relative to always side, as helpful front selections add $\VPHelpful$\,dB and harmful ones subtract $\VPHarmAbs$\,dB for a net gain of $\VPGain$\,dB. Selecting the higher-scoring view counts as helpful even when both views yield negative SI-SDRi. On the $\VPSameFrac$ mass assigned to side, the policy matches always side across both $\VPFracSS$ and $\VPFracFS$, so shared passive errors cancel.

On the $\VPXClips$ test mixtures, VoxPivot selects front $\VPXHeldLSwitch$ times relative to always side, helping on $\VPXVsSideHelp$ front-better mixtures, hurting on $\VPXVsSideHarm$ side-better mixtures, and matching always side on the remaining $\VPXVsSideSame$ mixtures. Under the held front camera $h_0=F$ in Tables S11 and S24, those $\VPXVsSideSame$ side choices form the $\VPXSwitches$ switches to side, with $\VPXHelpful$ helpful and $\VPXHarmful$ harmful switches, whereas the $\VPXVsSideHarm$ harmful front choices are missed switches, totaling $\VPXHarmful+\VPXMissed=\VPXWrongN$ errors.

\pagehead{Near-Tie Errors Beat Break-Even}{A prefix policy beats always side under equal margins when its symmetric error rate stays below $1-p$, and VoxPivot exceeds this prediction because its $\VPXWrongN$ errors fall on near ties}
\exhibit{1}{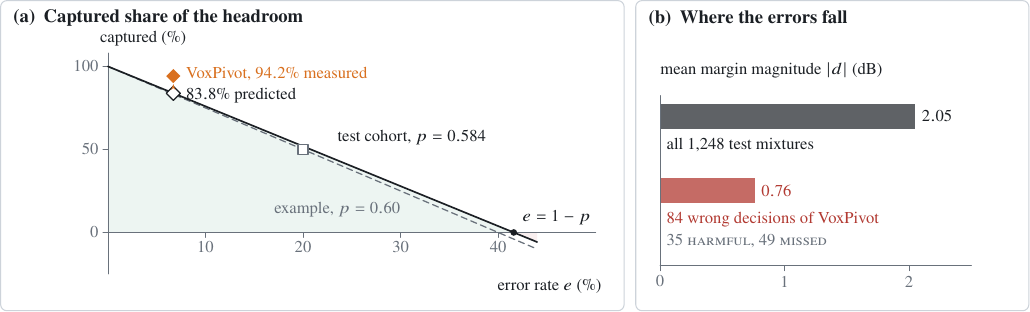}{S8}{\textbf{Break-even line under equal margins and VoxPivot's error distribution.} (a) Headroom recovery $1-e/(1-p)$ falls linearly with the symmetric error rate $e$ and hits zero at $e=1-p$, plotted for the synthetic example with $p=\VPSideFrac$ as a dashed line and the test cohort with $p=\VPXSideFrac$ as a solid line. VoxPivot recovers $\VPXRecover\%$, exceeding the $\VPXRecoverPred\%$ equal-margin prediction at $e=\VPXErr\%$. (b) Margin magnitudes of VoxPivot's $\VPXWrongN$ wrong decisions average $\VPXWrongMean$\,dB, well below the $\VPXMarginMean$\,dB mean over all test mixtures.}

Under equal margins, a prefix policy beats always side when its symmetric error rate stays below $1-p$, and VoxPivot exceeds this baseline prediction in Fig. 6 because its errors concentrate on near ties. Subtracting $O-P$ from $O-G$ under Eq.~(\ref{sx:regret}) derives this break-even relation for side-better share $p>0.5$ and conditional accuracies $r_F$ and $r_L$ on front-better and side-better mixtures. Always side errs on every front-better mixture, whereas $\pi$ errs on front-better mixtures assigned to side and side-better mixtures assigned to front. On front-better mixtures where $\pi$ also chooses side, both policies incur identical regret that cancels in $(O-G)-(O-P)$, leaving mean margin magnitudes $m_F$ and $m_L$ on the front-better and side-better subsets assigned to front,
\begin{equation}
 P-G=(1-p)\,r_F\,m_F-p\,(1-r_L)\,m_L .
 \label{sx:breakeven}
\end{equation}
Equation~(\ref{sx:breakeven}) holds for any tie-free margin distribution through its subset means.

Setting $m_F=m_L=m$ with unequal error rates $e_F=1-r_F$ and $e_L=1-r_L$ gives $P>G$ whenever $p\,e_L<(1-p)(1-e_F)$, so errors on the side-better majority require higher accuracy on the front-better minority. Under a symmetric error rate $e=e_F=e_L$, the net gain simplifies to $m(1-p-e)$, which stays positive if and only if $e<1-p$ and recovers a share $1-e/(1-p)$ of the $m(1-p)$ headroom. Table S6 and Figure S8a trace this linear decay in the synthetic example with $p=\VPSideFrac$ and $m=\VPMargin$\,dB, where $P-G$ drops from $\VPSensGainA$\,dB at $e=\VPSensErrA$ to zero at $e=\VPFrontFrac$ and turns negative above it.

\begin{table}[H]
\data{lrrrr}{\toprule Error rate $e$ & $\VPSensErrA$ & $\VPSensErrB$ & $\VPSensErrC$ & $\VPSensErrD$\\\midrule
Expected gain $P-G$ (dB) & $\VPSensGainA$ & $\VPSensGainB$ & $\VPSensGainC$ & $\VPSensGainD$\\\bottomrule}
\tname{S6}{Expected gain $P-G$ across error rates $e$ for $p=\VPSideFrac$ and $m=\VPMargin$\,dB.}
\end{table}

Overall accuracy alone does not determine $P-G$ because Eq.~(\ref{sx:breakeven}) weights errors by $m_L$ and correct minority selections by $m_F$, meaning rare errors on large margins can still push an accurate selector below $G$. On the test cohort with $p=\VPXSideFrac$ and $e=\VPXErr\%$, the equal-margin line predicts $\VPXRecoverPred\%$ headroom recovery, whereas VoxPivot recovers $\VPXRecover\%$. In Figure S8b, VoxPivot's $\VPXWrongN$ wrong choices, comprising $\VPXHarmful$ harmful and $\VPXMissed$ missed switches, average $\VPXWrongMean$\,dB in $|d|$ against $\VPXMarginMean$\,dB across all $\VPXClips$ mixtures. Regressing the continuous signed margin and tuning $\lambda$ on validation SI-SDRi steer errors onto near ties, provided the prefix carries the cross-modal cues isolated next.

\pagehead{Cross-Modal Cues Beat One Modality}{Holding the frozen extractor and prefix window fixed, adding mouth-audio correlations outperforms both audio-only and visual-only prefix controls}
\exhibit{1}{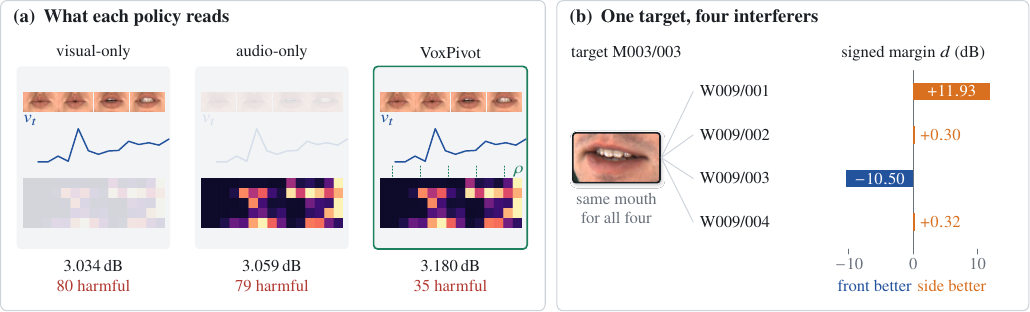}{S9}{\textbf{Single-modality prefix controls and interferer-driven flips.} (a) On the 0.60\,s prefix of Fig. 2, the visual-only control reads held mouth crops and motion $v_t$, the audio-only control reads mixture band log-energies, and VoxPivot adds their same-frame correlations $\rho$, reporting test SI-SDRi and harmful switches from Table 2 and Table S11. (b) For target clip M003/003 in Table 1, the signed margin flips sign across four interferers while the target mouth video stays identical, preventing any visual-only policy from tracking the better view.}

Restricting only which prefix signals enter $\phi(h)$ isolates the cross-modal cue behind Table 2 under the regret metric of Eq.~(\ref{sx:regret}). In Figure S9a, the visual-only control reads held mouth motion up to $t_0$ and assigns the same camera to a target clip across all interferers, missing the flips in Figure S9b. The audio-only control reads mixture band log-energies alone to test acoustic masking, whereas VoxPivot adds mouth-energy correlations to test whether held lip motion locks onto speech through interference.

\begin{table}[H]
{\footnotesize\begin{tabularx}{\linewidth}{@{}>{\raggedright\arraybackslash}p{.28\linewidth}>{\raggedright\arraybackslash}X@{}}\toprule Condition & What it tests\\\midrule
Best fixed camera throughout & Whether a static camera choice explains the gain without adaptation.\\
Audio-only or visual-only prefix & Whether cross-modal prefix cues improve on a single modality.\\
Suffix after $t_0$ replaced & Whether features and decisions depend only on the prefix, which holds by construction.\\\bottomrule\end{tabularx}\par}
\tname{S7}{Diagnostic controls isolating cross-modal selection from static views and leakage.}
\end{table}

Table S7 separates three regimes across the best fixed camera $G$, learned policy $P$, and per-mixture oracle $O$. Headroom $O-G$ near zero means one fixed camera suffices, whereas large headroom with $P\leq G$ means the prefix misses flips on unseen speakers. Exceeding both $G$ and single-modality controls confirms cross-modal prefix predictability, as in Table 2 and Table S11, where VoxPivot beats the audio-only and visual-only controls by $\VPXDiffAudio$ and $0.146$\,dB and cuts harmful switches from $\VPXAudioHarm$ and $80$ to $\VPXHarmful$.

All policies feed the same frozen Falcon extractor on the same mouth crops, clean target, and common suffix. Fine-tuning the extractor per policy would confound camera selection with backbone adaptation, whereas frozen weights isolate the decision audited by the separated records next.

\pagehead{Post-Decision Joins Audit Every Score}{Separating split, decision, and evaluation records until all camera choices are frozen enforces causal isolation and exact accounting identities}
\exhibit{1}{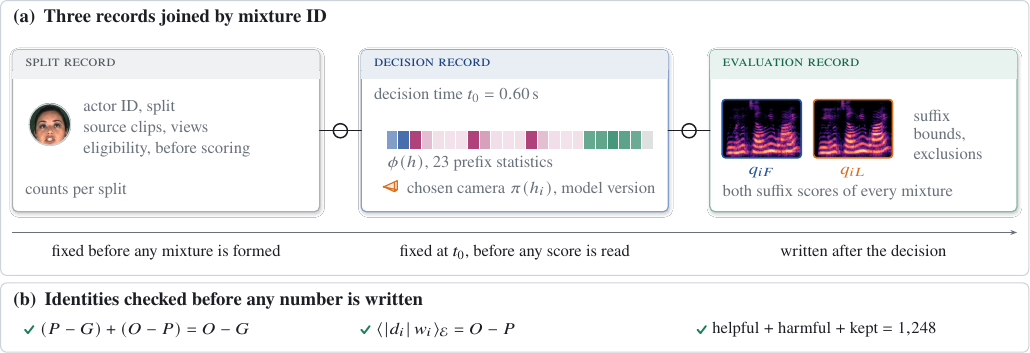}{S10}{\textbf{Separated split, decision, and evaluation records behind every reported score.} (a) Split, decision, and evaluation tables remain separate until all camera choices $\pi(h_i)$ are frozen and are then joined by mixture ID, illustrated with the 23 prefix statistics of Fig. 2. (b) Accounting identities verified automatically before generating any table.}

Joining split, decision, and evaluation records by mixture ID only after all camera choices are frozen prevents suffix scores from leaking into split construction or prefix decisions. In Figure S10a, the split record fixes eligible actors, split membership, and source coverage before mixing, the decision record logs $t_0$, $\phi(h_i)$, model version, and the selected camera $\pi(h_i)$, and the evaluation record stores paired suffix scores $(q_{iF},q_{iL})$, suffix boundaries, and exclusion codes. Table S8 maps these four evidence sources across the study.

\begin{table}[H]
{\footnotesize\begin{tabularx}{\linewidth}{@{}>{\raggedright\arraybackslash}p{.27\linewidth}>{\raggedright\arraybackslash}X@{}}\toprule Source & Role in the study\\\midrule
Measured MEAD pilot & Two-actor extraction scores and frames with explicit denominators.\\
Equal-margin example & Expected suffix scores, joint masses and regret across error rates.\\
Speaker-disjoint protocol & The $0.60$\,s prefix boundary, the actor split and the modality controls.\\
Paired-view replay & Suffix boundaries and paired view scores for every prefix decision.\\\bottomrule\end{tabularx}\par}
\tname{S8}{Evidence sources backing the pilot diagnostics, regret analysis, and unseen-speaker protocol.}
\end{table}

Every comparison enforces a common denominator and automated arithmetic checks across per-actor logs. For each test actor, the audit records valid target clips and interferers, both fixed-camera means, the policy mean, the per-mixture oracle mean, and helpful and harmful switch counts, keeping negative SI-SDRi and target-confused outputs in the denominator while logging missing references or failed prefix mouth crops with exclusion codes. All policies in a table share the mixtures that have both suffix scores and an admissible prefix for every compared selector. Before emitting any number in Figure S10b, table scripts verify under actor-balanced weighting that gain $P-G$ plus regret $O-P$ equals headroom $O-G$, margin-weighted wrong choices match Eq.~(\ref{sx:regret}), and action counts sum to the cohort size, grounding the population bound and ridge predictor derived next.
\pagehead{Sign-Changing Prefix Means Enable Gain}{On any actor-balanced population of admissible mixtures, $G\leq B\leq O$ holds and the best prefix policy strictly beats the best fixed camera if and only if $\mathbb E[d\mid h]$ changes sign}
\exhibit{1}{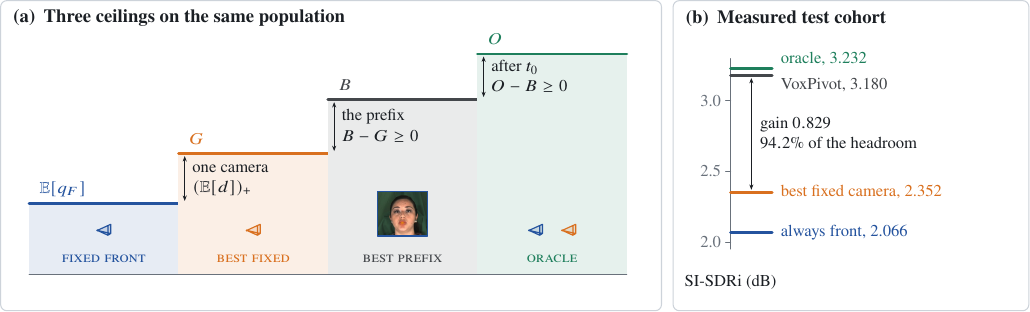}{S11}{\textbf{Population ordering $G\leq B\leq O$ and measured test-cohort recovery.} (a) Across one population of paired suffix outcomes, conditioning sequentially on a static orientation, the arrived prefix $h$, and the realized suffix pair $(q_F,q_L)$ orders the best fixed camera $G$, the best prefix policy $B$, and the per-mixture oracle $O$. (b) Measured actor-balanced means on the $\VPXClips$ test mixtures, where VoxPivot recovers $\VPXRecover\%$ of the oracle headroom $O-G$.}

On an actor-balanced population of admissible mixtures, the best fixed camera $G$, the best prefix policy $B$, and the per-mixture oracle $O$ satisfy $G\leq B\leq O$, with $B>G$ if and only if the prefix-conditional mean $\mu(h)=\mathbb E[d\mid h]$ takes both signs with positive probability. This section derives Eq. (4), which Fig. 3 illustrates, on the population of mixtures that have paired suffix scores $(q_F,q_L)$ and an admissible prefix $h=(x_{<t_0},z_{h_0,<t_0},h_0)$ for every compared policy. Weighting eligible actors equally and mixtures equally within each actor defines the population expectation $\mathbb E[\cdot]$ matching Eq. (2), with signed margin $d=q_L-q_F$ and $u_+=\max(u,0)$.

Because any prefix policy $\pi$ depends solely on $h$, iterated expectation gives $\mathbb E[q_{\pi(h)}]=\mathbb E[q_F]+\mathbb E[\mu(h)\mathbf 1\{\pi(h)=L\}]$. Selecting the side camera $L$ whenever $\mu(h)>0$ maximizes this expectation for every $h$, whereas restricting the choice to one static camera yields
\begin{equation}
 G=\mathbb E[q_F]+(\mathbb E[d])_+,\qquad
 B=\mathbb E[q_F]+\mathbb E[\mu(h)_+] ,
\end{equation}
where $(\mathbb E[d])_+$ is the population gain of the best fixed camera over always front. Subtracting $G$ from $B$ isolates the largest gain attainable by any causal prefix policy,
\begin{equation}
 B-G=\mathbb E[\mu(h)_+]-(\mathbb E[d])_+\geq0,
\end{equation}
which is non-negative by Jensen's inequality because $u\mapsto u_+$ is convex and $\mathbb E[\mu(h)]=\mathbb E[d]$. When $\mathbb E[d]\geq0$, this prefix value equals $\mathbb E[(-\mu(h))_+]$, the expected gain from selecting front on prefixes that favor front, and when $\mathbb E[d]<0$, it equals $\mathbb E[\mu(h)_+]$. Consequently, $B>G$ holds if and only if $\mu(h)$ takes both signs with positive probability, whereas a single-signed $\mu(h)$ leaves $B=G$ even when realized margins $d$ flip sign.

The per-mixture oracle observes $(q_F,q_L)$ before choosing and achieves $O=\mathbb E[q_F]+\mathbb E[d_+]$. Applying conditional Jensen's inequality to $u\mapsto u_+$ given $h$ yields
\begin{equation}
 \mathbb E[\mu(h)_+]
 \leq\mathbb E[\mathbb E[d_+\mid h]]
 =\mathbb E[d_+] ,
\end{equation}
so $O-B=\mathbb E[d_+-\mu(h)_+]\geq0$ quantifies the value of information that arrives after $t_0$. Realized interferer flips therefore create oracle headroom $O>G$ and translate into deployable prefix value $B>G$ whenever $h$ predicts their conditional sign.

Any learned prefix policy has population mean $P\leq B$ and beats the best fixed camera in the population whenever its estimation loss $B-P$ from finite training actors, fixed features, and speaker shift stays below the prefix value $B-G$. Because $G\leq B\leq O$ orders population expectations, it neither bounds finite-sample test means nor guarantees $P>G$ on unseen test actors. Empirically, VoxPivot beats the best fixed camera in all six unseen-actor folds of Table S18 by estimating $\mu(h)$ with the 23-statistic ridge predictor specified next.

\pagehead{23-Statistic Ridge Predicts Margins}{VoxPivot maps $\VPXFeatAudio$ audio, $\VPXFeatMotion$ mouth-motion, and $\VPXFeatJoint$ cross-modal correlation statistics plus the held-camera indicator through an actor-balanced 24-parameter ridge regressor}
\exhibit{1}{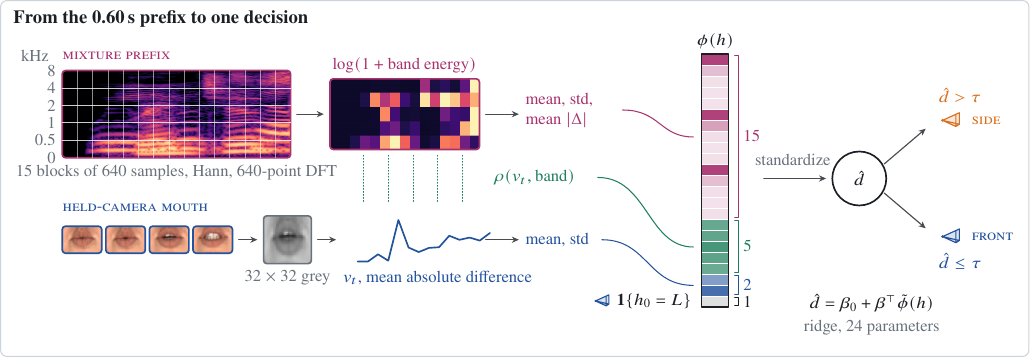}{S12}{\textbf{Causal 23-statistic prefix representation and ridge decision on the 0.60\,s prefix of Fig. 2.} Fifteen 640-sample blocks yield $\VPXFeatAudio$ band log-energy statistics, $32\times32$ gray mouth crops yield $\VPXFeatMotion$ motion statistics from $v_t$, their frame-aligned correlations yield $\VPXFeatJoint$ joint statistics, and the held-camera indicator completes $\phi(h)\in\mathbb R^{23}$, which the ridge regressor maps to $\hat d$.}

\lead{Audio statistics}Summarizing the $0.60$\,s prefix into $\VPXFeatAudio$ audio, $\VPXFeatMotion$ motion, and $\VPXFeatJoint$ joint statistics plus $\mathbf 1\{h_0=L\}$ estimates $\mu(h)$ causally with 24 parameters. Indexing the 15 prefix steps as $t=1,\ldots,15$, matching zero-based frames 0 to 14 in Figure S3, splits the 9,600 prefix samples into 15 non-overlapping 640-sample blocks aligned with the prefix frames. Each block is weighted by a symmetric Hann window and transformed by a 640-point real discrete Fourier transform, and squared magnitudes divided by window energy are averaged over five bands bounded by 0, 500, 1,000, 2,000, 4,000, and 8,000\,Hz. Each band includes its lower edge and excludes its upper edge except the last band, which includes the Nyquist frequency, and $\log(1+u)$ yields five 15-step trajectories whose mean, population standard deviation, and mean absolute first difference form the $\VPXFeatAudio$ audio statistics.

\lead{Visual and joint statistics}Each causally cropped mouth frame is converted to gray as $0.299R+0.587G+0.114B$, scaled to $[0,1]$, and bilinearly resized to $32\times32$. Over prefix steps $t=2,\ldots,15$, which compare zero-based prefix frames 1 to 14 against their preceding prefix frame without reading suffix frame 15, the motion trace $v_t$ is the mean absolute pixel difference from the previous crop, and its mean and population standard deviation give the $\VPXFeatMotion$ motion statistics. Across the same 14 steps $t=2,\ldots,15$, Pearson correlations between $v_t$ and the five band trajectories give the $\VPXFeatJoint$ joint statistics, set to zero if either variance is zero, and $\mathbf 1\{h_0=L\}$ completes $\phi(h)\in\mathbb R^{23}$.

\lead{Weighted ridge regression}With $I_a$ denoting the admissible training mixtures of actor $a$ that have paired suffix scores and $\mathcal T=\{a\mid |I_a|>0\}$, mixture $i\in I_a$ receives weight $\omega_i=1/(|\mathcal T|\,|I_a|)$ so all training actors contribute equally. Weighted means and population variances on $\mathcal T$ standardize training, validation, and test features into $\tilde\phi_i$, mapping constant features to zero, and the regressor solves
\begin{equation}
 (\beta_0,\beta)=\arg\min_{b_0,b}\sum_i \omega_i\big(d_i-b_0-b^\top\tilde\phi_i\big)^2+\lambda\|b\|_2^2,
\end{equation}
matching Eq. (1) with unpenalized intercept $b_0$ and $b\in\mathbb R^{23}$. Choosing $\lambda\in\{10^k\mid k=-4,-3,\ldots,4\}$ maximizes validation actor-balanced mean SI-SDRi with exact ties broken toward larger $\lambda$, and $(\beta_0,\beta)$ and the standardization statistics are frozen without validation refitting before test evaluation.

\lead{Decision and controls}At test time, $\hat d=\beta_0+\beta^\top\tilde\phi(h)$ selects the side camera when $\hat d>\tau$ and the front camera otherwise, with $\lambda=1$ and $\tau=0$ chosen on validation actors in Tables S22 and S23. Under the same standardization, $\lambda$ grid, and splits, the audio-only control retains the $\VPXFeatAudio$ audio statistics and $\mathbf 1\{h_0=L\}$, and the visual-only control retains the $\VPXFeatMotion$ motion statistics and $\mathbf 1\{h_0=L\}$, evaluated next on the unseen-speaker cohort.

\pagehead{Fewer Bad Switches Drive Test Gains}{Across $\VPXClips$ speaker-disjoint test mixtures, all prefix policies switch at similar rates, and VoxPivot leads by cutting harmful switches to $\VPXHarmful$}
On the speaker-disjoint cohort of Table 2, VoxPivot recovers $\VPXRecover\%$ of the oracle headroom on unseen speakers by cutting harmful switches from the held front camera. Detailing the unseen-speaker setup of Tables 2 to 4, Table S9 splits $\VPXActAll$ MEAD actors before mixing into $\VPXActTrain$ training, $\VPXActVal$ validation, and $\VPXActTest$ test actors with zero overlap across designated-speaker and interferer roles. Each actor contributes $\VPXPerActor$ mixtures, $\VPXPerSir$ per input SIR at $-5$, $0$, $+5$, and $+10$\,dB, and decisions at $t_0=0.60$\,s read only the $\VPXFeatAudio$ audio, $\VPXFeatMotion$ motion, and $\VPXFeatJoint$ joint statistics plus the held-camera indicator.

\begin{table}[H]
\data{lrr}{\toprule Split & Actors & Mixtures\\\midrule
\VPXSplitRows\bottomrule}
\tname{S9}{Speaker-disjoint actor and mixture counts per split.}
\end{table}
\begin{table}[H]
\data{lrr}{\toprule Better view & $n$ & mean $d$\\\midrule
\VPXCohortRows\bottomrule}
\tname{S10}{Test mixtures by better view and mean margin $d$ in dB.}
\end{table}

Table S10 shows that always side leads fixed views through mixture frequency while margin magnitudes stay symmetric, motivating the equal-margin baseline in Fig. 6. Side-better and front-better mixtures have nearly equal mean margins of $+\VPXCohLD$ and $-\VPXCohFD$\,dB with zero ties, placing always front at $\VPXFront$\,dB, always side at $\VPXSide$\,dB, and the per-mixture oracle at $\VPXOracle$\,dB for $\VPXHeadroom$\,dB of headroom. Table S12 links this cohort to every split and session across the study.

\begin{table*}[!t]
\data{lrrrr}{\toprule Policy & Switches & Harmful & Harmful/all & Harmful/switch\\\midrule
\VPXSwitchRows\bottomrule}
\tname{S11}{Switch counts from the held front camera on the $\VPXClips$ test mixtures, with harmful rates in \%.}
\end{table*}
\begin{table*}[!t]
{\footnotesize\begin{tabularx}{\linewidth}{@{}>{\raggedright\arraybackslash}p{.16\linewidth}>{\raggedright\arraybackslash}X>{\raggedright\arraybackslash}p{.09\linewidth}>{\raggedright\arraybackslash}p{.15\linewidth}r>{\raggedright\arraybackslash}p{.12\linewidth}@{}}\toprule Cohort & Sources & SIR (dB) & Scored window & $N$ & Used for\\\midrule
Interferer-swap matrix & 8 target clips of M003 and W009, 4 interferer clips of the other actor each & 0 & window shared by the 4 mixtures of a target clip & 32 & Table 1\\
Pilot & the same 8 target clips, 1 interferer clip of the other actor each & $-$5, 0, +5 & full utterance & 24 & Figs. 4--5, Table~S15\\
Training split & \VPXActTrain{} actors & $-$5 to +10 & suffix after $t_0$ & \VPXMixTrain{} & ridge fit\\
Validation split & \VPXActVal{} actors & $-$5 to +10 & suffix after $t_0$ & \VPXMixVal{} & $\lambda$ and $\tau$\\
Test split & \VPXActTest{} actors & $-$5 to +10 & suffix after $t_0=0.6$\,s & \VPXClips{} & Tables 2--4\\
Six-fold rotation & \VPXActAll{} actors, 2 tested per fold & $-$5 to +10 & suffix after $t_0=0.6$\,s & \VPXClips{} per fold & Table 3, Table~S18\\
Decision times & test split, $t_0$ from 0.2 to 1.2\,s & $-$5 to +10 & suffix after each $t_0$ & \VPXClips{} each & Table 3, Table~S14\\
60\textdegree{} camera transfer & selector trained at 30\textdegree{}, new actors tested at 60\textdegree{} & -- & -- & -- & Table 3, Table~S13\\
Other extractors & AV-SepFormer and SEANet, selector trained per extractor & -- & -- & -- & Table~S26\\
Other selectors & audio and AV models on the test split & $-$5 to +10 & suffix after $t_0=0.6$\,s & \VPXClips{} & Tables~S27--S28\\
New sessions & controlled reverberation and mouth occlusion & 0 or $-$5 & -- & -- & Table~S30\\
Real conversations & continuous conversations of real speakers & -- & -- & 400 events & Table~S31\\\bottomrule\end{tabularx}\par}
\tname{S12}{Cohort ledger across the main paper and supplement. Mixtures add recorded MEAD clips with only target video extracted, scored by SI-SDRi except in Table S31, and dashes mark values that the run records do not list.}
\end{table*}

Table S11 shows that prefix selectors switch at similar rates and separate by switch precision. From the held front camera, every prefix policy and ablation switches on 641 to 723 mixtures near the 729 oracle switches, yet VoxPivot makes $\VPXHelpful$ helpful and $\VPXHarmful$ harmful switches across $\VPXSwitches$ moves plus $\VPXMissed$ missed switches for $\VPXWrongN$ errors, gaining $\VPXNetFront$\,dB over always front and $\VPXGain$\,dB over always side. Thresholding at $\tau=0.25$\,dB cuts harmful switches to 29, whereas shuffled mouth frames raise them to 105 above feature-drop variants, motivating the angle and timing tests next.

\pagehead{Gains Hold Across Angles and Times}{VoxPivot stays ahead of the audio-only selector under $30^\circ$-to-$60^\circ$ camera transfer and ahead of the best fixed camera at every decision time from $0.2$\,s to $1.2$\,s}
VoxPivot stays ahead of the audio-only selector at a wider viewing angle and ahead of the best fixed camera at every decision time, which substantiates Table 3. Apart from the $60^\circ$ camera transfer in Table S13, all runs evaluate the $\VPXClips$ test mixtures of the $\VPXActTest$ held-out actors with $h_0=F$ after fitting on the $\VPXActTrain$ training actors and tuning on the $\VPXActVal$ validation actors.

\begin{table}[H]
\data{lrrrrrr}{\toprule Setting & Fixed & Audio & VoxPivot & Oracle & Gain & Capture\\\midrule
\VPXRobustRows\bottomrule}
\tname{S13}{Left-$30^\circ$ to left-$60^\circ$ transfer on unseen actors in dB, with capture in \%.}
\end{table}

Table S13 tests whether the 23 prefix statistics carry over when transferring from MEAD's left-$30^\circ$ view to unseen actors filmed at left-$60^\circ$, with $60^\circ$ runs reported at two decimals. Without calibration, VoxPivot gains $\VPXAngMinGain$\,dB over the $60^\circ$ fixed camera and beats the audio-only selector by $\VPXZeroOverAudio$\,dB. Calibrating both selectors on independent $60^\circ$ data lifts VoxPivot to $\VPXWideVox$\,dB for a $\VPXWideGain$\,dB gain that recovers $\VPXWideRec\%$ of the headroom in the Capture column and stays $\VPXWideOverAudio$\,dB above the calibrated audio-only selector, while Table S14 varies $t_0$.

\begin{table}[H]
\data{lrrrrrr}{\toprule $t_0$ & Fixed & VoxPivot & Oracle & Gain & Regret & Acc.\\\midrule
\VPXPrefixRows\bottomrule}
\tname{S14}{Decision-time sweep scored on each $t_0$ suffix in dB, with accuracy in \%.}
\end{table}

Because each decision time $t_0$ scores its own suffix after $t_0$, fixed-camera and oracle means shift with $t_0$ and Table S14 compares timing through gain and regret. VoxPivot gains $0.690$ to $\VPXGain$\,dB over the best fixed camera across $t_0$ from $0.2$ to $1.2$\,s. Oracle regret drops from $\VPXMinTRegret$\,dB at $0.2$\,s and $\VPXMidTRegret$\,dB at $0.3$\,s to $\VPXRegret$\,dB at $0.6$\,s and $\VPXLongTRegret$\,dB at $1.2$\,s, while harmful-switch rates fall from $\VPXShortHarm\%$ at $0.3$\,s to $\VPXFullHarm\%$ at $0.6$\,s and $\VPXLongHarm\%$ at $1.0$\,s, showing that $0.6$\,s captures most attainable value early.

\pagehead{Gains Hold Across Folds and Budgets}{VoxPivot's advantage holds across pilot slices, bootstrap resampling, all six unseen-actor folds, true-SIR controls, hyperparameter sweeps, and single-stream latency budgets}
Subset stratification, bootstrap intervals, six-fold actor rotation, SIR controls, and serving benchmarks confirm that VoxPivot's gain holds across speaker pairs and operating budgets. Stratifying the 24 pilot mixtures of Fig. 5 by SIR and actor in Table S15 shows that the side camera wins every subset with at most $\VPSliceMax$\,dB of headroom, shrinking to $\VPSliceKept$\,dB on the $\VPSliceKeptN$ mixtures where at least one view retains the target.

\begin{table}[H]
\data{lrrrrrr}{\toprule Subset & $n$ & Front & Side & Oracle & Headroom & Wins\\\midrule
\VPSliceRows\bottomrule}
\tname{S15}{Pilot subsets by input SIR and target actor, showing SI-SDRi in dB and side wins.}
\end{table}

\begin{table}[H]
\data{lrr}{\toprule Policy & Mean & 95\% interval\\\midrule
\VPXCIRows\bottomrule}
\tname{S16}{Paired bootstrap 95\% intervals in dB over 2,000 test resamples.}
\end{table}
\begin{table}[H]
\data{rrcrrr}{\toprule Bin & $n$ & range & $\hat d$ & $d$ & Sw.\\\midrule
\VPXBinRows\bottomrule}
\tname{S17}{Ten equal bins of predicted margin $\hat d$ with measured $d$ in dB and switch rate in \%.}
\end{table}

\begin{table}[H]
\data{lrrrrrrrr}{\toprule Fold & 1 & 2 & 3 & 4 & 5 & 6 & Mean & SD\\\midrule
\VPXFoldTRows\bottomrule}
\tname{S18}{Six-fold rotation in dB and accuracy in \%, where TalkNet and Sync denote the TalkNet-style and Sync-style selectors.}
\end{table}

Tables S16 to S18 show that the gain generalizes beyond the main test pair with calibrated margin estimates. In Table S16, paired bootstrap intervals exclude zero over always side at $[\VPXCIFixedLo,\VPXCIFixedHi]$\,dB and over the audio-only control at $[\VPXCIAudioLo,\VPXCIAudioHi]$\,dB, with VoxPivot's $3.091$\,dB lower bound exceeding every non-oracle mean, including the $3.061$\,dB per-clip rule. Across ten $\hat d$ bins in Table S17, mean measured $d$ rises monotonically from $-3.779$ to $3.842$\,dB, switching on $\VPXBinZero\%$ of Bin 5 around zero and $100\%$ above it. Rotating the test pair across all $\VPXActAll$ actors in Table S18, VoxPivot leads TalkNet-style, Sync-style, and single-modality selectors in all six folds, gaining $\VPXFoldGain\pm\VPXFoldGainSd$\,dB over the best fixed camera with at least $\VPXFoldMinGain$\,dB per fold and beating the audio-only control by $\VPXFoldAudioDiffLo$ to $\VPXFoldAudioDiffHi$\,dB.

\begin{table}[H]
\data{lrrrr}{\toprule Policy & SI-SDRi & Gain & Regret & Acc.\\\midrule
\VPXSirCtlRows\bottomrule}
\tname{S19}{Interference-level controls on the test split in dB, with accuracy in \%.}
\end{table}
\begin{table}[H]
\data{lrrrrr}{\toprule SIR & $n$ & train $d$ & Rule & Ours & Diff.\\\midrule
\VPXSirRows\bottomrule}
\tname{S20}{Mean training margin, true-SIR rule, and VoxPivot across input SIR levels in dB.}
\end{table}

Tables S19 and S20 rule out input interference level as an explanation for VoxPivot's choices. Reading the true input SIR in Table S19 yields only $\VPXSirRuleGain$\,dB of gain for the true-SIR rule and $\VPXSirRidgeGain$\,dB for an SIR-only ridge, against $\VPXGain$\,dB for VoxPivot. In Table S20, the training mean margin crosses zero between $+5$ and $+10$\,dB, so the true-SIR rule selects front only at $+10$\,dB, whereas VoxPivot beats it at every SIR by $\VPXSirMinDiff$ to $\VPXSirMaxDiff$\,dB and peaks at $+5$\,dB where near-zero mean margin makes camera preference mixture-specific.

\begin{table}[H]
\data{lrrrrrr}{\toprule Scheme & Streams & Feature & Decision & Extraction & Total & Mbps\\\midrule
\VPXLatRows\bottomrule}
\tname{S21}{Per-call module latency in ms and uplink video bandwidth in Mbps in our implementation.}
\end{table}

Table S21 confirms that prefix selection preserves single-stream serving cost. Computing the 23 statistics in $0.423$\,ms and the linear decision in $0.068$\,ms adds $\VPXLatAdd$\,ms to the $\VPXLatFixed$\,ms Falcon call at $\VPXMbpsOne$\,Mbps, whereas two-view fusion requires $\VPXLatFusion$\,ms and $\VPXMbpsTwo$\,Mbps.

\begin{table}[H]
\data{lrrr}{\toprule $\lambda$ & Val. & Test & Regret\\\midrule
\VPXLamRows\bottomrule}
\tname{S22}{Validation and test SI-SDRi and regret across $\lambda$ in dB.}
\end{table}
\begin{table}[H]
\data{lrrrrr}{\toprule $\tau$ & Val. & Test & Sw. & Harm. & Share\\\midrule
\VPXTauRows\bottomrule}
\tname{S23}{Validation utility, test SI-SDRi, and switches across thresholds $\tau$ in dB.}
\end{table}

Tables S22 and S23 show stable test quality around the validation-selected $\lambda=1$ and $\tau=0$, with test columns shown only for sensitivity. The threshold $\tau=0$ maximizes validation utility at $3.1275$, ahead of $3.1265$ at $\tau=0.25$\,dB. Across $\lambda$ from $10^{-2}$ to $10^{2}$, test SI-SDRi stays at or above $\VPXLamRangeLo$\,dB. Raising $\tau$ on the frozen fit trades minor SI-SDRi drops for fewer bad moves, cutting harmful switches from $\VPXHarmful$ to 29 at $\tau=0.25$\,dB in Table 4 and to 19 at $\tau=0.35$\,dB for $0.020$\,dB.

\begin{table}[H]
\data{lrrrr}{\toprule Held & SI-SDRi & Regret & Sw. & Harm.\\\midrule
\VPXHeldRows\bottomrule}
\tname{S24}{Action counts under front-held and side-held conventions for identical choices.}
\end{table}
\begin{table}[H]
\data{lrrrr}{\toprule Predictor & SI-SDRi & Regret & Acc. & Params\\\midrule
\VPXMlpRows\bottomrule}
\tname{S25}{Linear ridge regressor against a two-layer MLP on the test split.}
\end{table}

Tables S24 and S25 verify invariance to the held-camera label and sufficiency of linear capacity. Holding the side camera with identical final choices keeps SI-SDRi at $\VPXVox$\,dB while recounting actions as $\VPXHeldLSwitch$ front switches and $\VPXHeldLHarm$ harmful switches, and a $\VPXMlpParams$-parameter MLP reaches $\VPXMlpSi$\,dB below the 24-parameter ridge before testing other extractors and selectors next.

\pagehead{AV Cues Transfer Across Extractors}{VoxPivot's gain over audio-only selection persists with AV-SepFormer and SEANet and exceeds nonlinear audio-only selectors while prefix audio and video stay aligned}
VoxPivot's visual advantage over audio-only selection holds across stronger extractors and nonlinear selector families whenever prefix audio and lip motion stay aligned. Below, $G$ denotes the best fixed camera, $A$ the audio-only selector, $P$ VoxPivot, and $O$ the per-mixture oracle, with new runs reported at two decimals alongside full-precision Falcon.

\begin{table}[H]
\data{lrrrrrrr}{\toprule Extractor & $G$ & $A$ & $P$ & $O$ & $P-G$ & $P-A$ & Capture\\\midrule
\VPXExtrRows\bottomrule}
\tname{S26}{Extractor transfer with retrained selectors in dB, with headroom capture in \%.}
\end{table}

Replacing Falcon with AV-SepFormer or SEANet in Table S26 raises fixed-camera SI-SDRi to $5.42$ and $6.14$\,dB and narrows the oracle headroom. Even so, retrained VoxPivot gains $\VPXSepGain$ and $\VPXSeaGain$\,dB over $G$ to recover $\VPXSepRec\%$ and $\VPXSeaRec\%$ of the headroom, while beating the retrained audio-only selector by $\VPXSepOverAudio$ and $\VPXSeaOverAudio$\,dB comparable to the $\VPXDiffAudio$\,dB increment on Falcon.

\begin{table}[H]
\data{lrrrr}{\toprule Selector & SI-SDRi & Switches & Harmful & Harm/all\\\midrule
\VPXSelRows\bottomrule}
\tname{S27}{Linear and nonlinear selectors and correlation ablations on the test split in dB.}
\end{table}

Table S27 shows that the cross-modal input cue drives this gap where extra audio-only capacity cannot. Scaling audio-only selection from ridge to an MLP, tree model, or temporal network peaks at $\VPXTempAudioSi$\,dB with $\VPXTempAudioHarm$ harmful switches, still below the 24-parameter VoxPivot ridge at $3.18$\,dB and $\VPXHarmful$ harmful switches, whereas a small AV temporal model reaches $\VPXTempAvSi$\,dB with $\VPXTempAvHarm$ harmful switches. Shifting the five prefix correlations drops AV ridge to $3.08$\,dB with 70 harmful switches and refitting without them yields $3.10$\,dB with 75, motivating the alignment sweep in Table S28.

\begin{table}[H]
\data{rrrr}{\toprule Shift (ms) & $A$ & $P$ & $P-A$\\\midrule
\VPXSyncRows\bottomrule}
\tname{S28}{Mouth-trace shift against the audio temporal model $A$ in dB.}
\end{table}

Table S28 shifts only the selector's prefix mouth trace and recomputes the five correlations while feeding Falcon an unshifted synchronized suffix, comparing against the $\VPXTempAudioSi$\,dB audio temporal model $A$ of Table S27. VoxPivot retains a positive lead through $80$\,ms, or two video frames, and falls behind at $160$\,ms, confirming reliance on frame-level lip-energy alignment.

Figure S13 illustrates these selector differences on four archived single-mixture suffix outputs where compared policies read the identical $0.60$\,s prefix and frozen Falcon extracts the selected view. In Figure S13a and S13b, applying the frozen 23-statistic ridge and its single-modality controls unchanged to unseen MEAD actors from a six-actor extension including M023, M024, and W028 shows the visual-only control misled by a clear front face and the audio-only control misled by mixture energy, whereas VoxPivot chooses the target-preserving camera to gain $14.33$ and $11.53$\,dB. In Figure S13c and S13d on core-cohort clip M005/004, VoxPivot retains the front view while Sync-style and TalkNet-style switch to side, gaining $12.86$ and $6.36$\,dB.

\exhibit{.9}{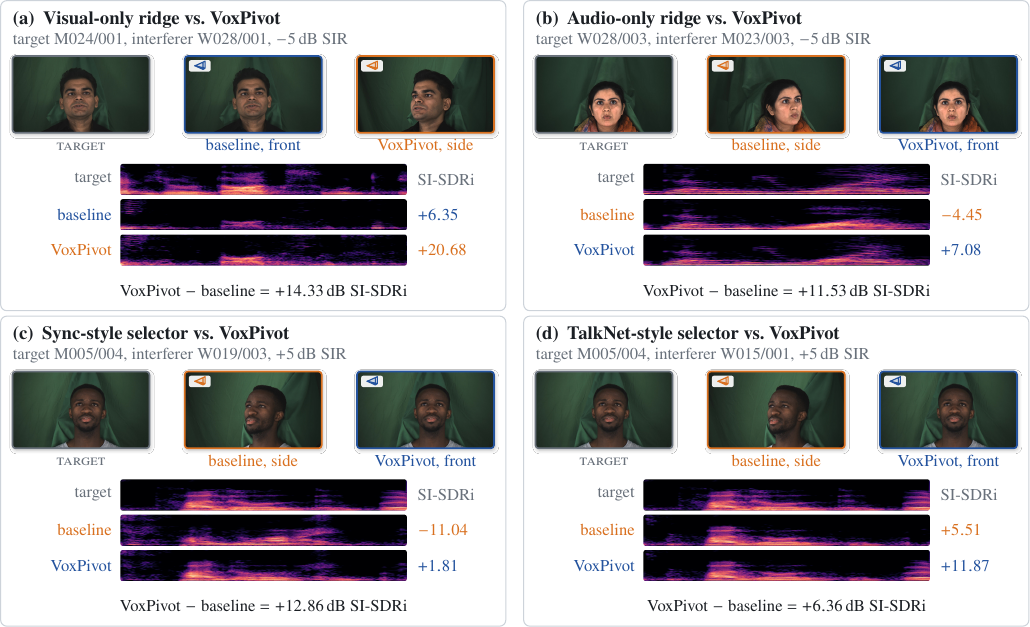}{S13}{\textbf{Archived single-mixture selector comparisons on unseen-actor suffix spectrograms.} (a, b) Six-actor extension cases comparing VoxPivot with visual-only and audio-only controls. (c, d) Core-cohort cases on clip M005/004 comparing VoxPivot with Sync-style and TalkNet-style selectors. Frame borders mark front in blue and side in orange, suffix spectrograms after $t_0=0.60$\,s span 0--5\,kHz normalized to each clip's peak, and SI-SDRi scores come from archived audio.}

\pagehead{Avoiding Confusion Aids Real Sessions}{Preventing target-confusing extractions drives most of VoxPivot's gain and carries over to degraded sessions, real conversations, equal-payload uplinks, and switching gaps}
Avoiding views that trigger target confusion drives most of VoxPivot's gain and carries over to reverberant or occluded sessions, real conversations, equal-payload uplinks, and switching gaps. All runs below are reported at two decimals with $G$ denoting the fixed camera, $A$ the audio-only selector, $P$ VoxPivot, and $O$ the per-mixture oracle.

\begin{table}[H]
\data{lrrrrr}{\toprule Group & Weight (\%) & Fixed side & $P$ & $O$ & $P-$side\\\midrule
\VPXConfRows\bottomrule}
\tname{S29}{Gain by target confusion under actor-balanced weights in \% and means in dB.}
\end{table}

Table S29 groups mixtures by target confusion, where an extracted output lies closer to the interferer than to the target. On the $15\%$ actor-balanced group where only the side view confuses the target, fixed side drops to $-5.00$\,dB whereas VoxPivot selects front to reach $-0.80$\,dB, a $\VPXConfSideGain$\,dB recovery. Where neither or both views confuse the target, selection shifts SI-SDRi by at most $0.20$\,dB, so the side-only group outweighs all other groups combined even at $15\%$ of the weight.

\begin{table}[H]
\data{lrrrrrr}{\toprule Condition & $G$ & $A$ & $P$ & $O$ & $P-G$ & $P-A$\\\midrule
\VPXAcouRows\bottomrule}
\tname{S30}{New recording sessions under reverberation and mouth occlusion in dB.}
\end{table}

Table S30 tests cross-modal prefix selection in separately recorded sessions with acoustic reflections or visual degradation. Across mild and moderate reverberation at $0$\,dB SIR, strong reverberation at $-5$\,dB SIR, and partial mouth occlusion at $0$\,dB SIR, VoxPivot beats $G$ by $\VPXAcouMinGain$ to $\VPXAcouMaxGain$\,dB and $A$ by $\VPXAcouMinOverAudio$ to $\VPXAcouMaxOverAudio$\,dB.

\begin{table}[H]
\data{lrrrr}{\toprule Policy & WER & Identity errors & Events & Error rate\\\midrule
\VPXConvRows\bottomrule}
\tname{S31}{Real conversations over $\VPXIdEvents$ events, with target WER and identity-error rates in \%.}
\end{table}

Table S31 evaluates downstream transcription and speaker continuity across $\VPXIdEvents$ decision events in continuous real-speaker conversations. VoxPivot lowers target word error rate from $\VPXWerFixed\%$ for the training-selected camera and $\VPXWerAudio\%$ for the strong audio-only selector to $\VPXWerVox\%$, while cutting identity errors from 34 and 27 to 21, or $\VPXIdVox\%$ against $\VPXIdFixed\%$ and $\VPXIdAudio\%$.

\begin{table}[H]
\data{lrrr}{\toprule Scheme & Payload (Mbps) & SI-SDRi & Streams\\\midrule
\VPXRateRows\bottomrule}
\tname{S32}{One-stream and two-stream schemes at $3.80$\,Mbps payload and full-rate reference in dB.}
\end{table}

Table S32 compares one-stream selection against dual-stream compression at a shared $3.80$\,Mbps uplink payload on the moderate-reverberation sessions of Table S30. Streaming one full-quality view chosen by VoxPivot reaches $\VPXRateVox$\,dB, beating two half-bitrate streams at $\VPXRateHalf$\,dB and two reduced-frame-rate streams at $\VPXRateFps$\,dB. Dual mouth-region streaming reaches $\VPXRateRoi$\,dB, $\VPXRateRoiGap$\,dB higher, yet requires keeping two cameras active simultaneously.

\begin{table}[H]
\data{rrrrrr}{\toprule Gap (ms) & $G$ & $A$ & $P$ & $P-G$ & $P-A$\\\midrule
\VPXGapRows\bottomrule}
\tname{S33}{SI-SDRi in dB when switching blanks video for the stated gap.}
\end{table}

Table S33 bounds tolerable camera-handoff latency by blanking video during switches on the same sessions. VoxPivot beats the audio-only selector across all tested gaps through $320$\,ms and stays above the fixed camera at $3.27$\,dB for gaps up to $\VPXGapPosMax$\,ms, or four video frames, retaining $3.60$\,dB within an $80$\,ms two-frame handoff budget.